\RequirePackage[svgnames,table]{xcolor}
\documentclass[11pt,letterpaper]{merged_style}
\usepackage[numbers,sort&compress]{natbib}
\usepackage{cuted} 
\usepackage{currfile} 
\usepackage{caption}

\renewcommand{\paragraph}[1]{\vspace{.5em}\noindent\textbf{#1}}

\usepackage[T1]{fontenc} \usepackage{algorithm}
\usepackage{algpseudocode}
\usepackage{amsthm}
\usepackage{needspace}
\usepackage{array}
\usepackage{multirow}
\usepackage{booktabs}
\usepackage{makecell}
\usepackage{colortbl}
\definecolor{oursblue}{RGB}{232,243,252}
\definecolor{stdgray}{gray}{0.46}
\definecolor{bestmeanlightblue}{RGB}{55,155,215}
\newcommand{\bestmean}[1]{\textcolor{bestmeanlightblue}{\textbf{#1}}}
\newcommand{\stddev}[1]{\textnormal{\unboldmath\textcolor{stdgray}{\ensuremath{\pm\,\textnormal{#1}}}}}
\newsavebox{\overallresultsbox}
\newcommand{\meanstd}[2]{\shortstack[c]{#1\\[-1pt]\scalebox{0.72}{\stddev{#2}}}}
\newcommand{\scalingbudget}[1]{\shortstack[c]{#1\\[-1pt]\scalebox{0.72}{\phantom{\stddev{0.00}}}}}
\newcommand{\topmeanstd}[2]{\vtop{\offinterlineskip\halign{\hfil##\hfil\cr#1\cr\noalign{\kern 2pt}\scalebox{0.72}{\stddev{#2}}\cr}}}
\newcommand{\latencyvalue}[2]{\topmeanstd{$#1$}{#2}}

\definecolor{cvprblue}{rgb}{0.21,0.49,0.74}
\hypersetup{breaklinks=true,pdftitle={Reading the Flow: Likelihood-Guided Action Sampling for Vision-Language-Action Models},pdfauthor={Lingfeng Li, Zhongjian Qiao, Yang Zhang, Linghua Zhang, Yaoyu Chang, Shenglang Zhang, Yuexin Shen, Chenjia Bai, Shuang Qiu}}
\makeatletter
\providecommand{\theHALG@line}{\thealgorithm.\arabic{ALG@line}}
\makeatother

\DeclareMathOperator*{\argmax}{arg\,max}

\title{Reading the Flow: Likelihood-Guided Action Sampling for Vision-Language-Action Models}
\author{\begin{minipage}{\textwidth}
\centering
Lingfeng Li\textsuperscript{1},\quad
Zhongjian Qiao\textsuperscript{1},\quad
Yang Zhang\textsuperscript{2,4},\quad
Linghua Zhang\textsuperscript{1},\quad
Yaoyu Chang\textsuperscript{1},\quad
Shenglang Zhang\textsuperscript{1},\quad
Yuexin Shen\textsuperscript{3},\quad
Chenjia Bai\textsuperscript{4,5},\quad
Shuang Qiu\textsuperscript{\normalfont \textdagger, 1}
\par\vspace{10pt}
{\Affilfont
\textsuperscript{1}City University of Hong Kong\qquad
\textsuperscript{2}Tsinghua University\\
\textsuperscript{3}University of Science and Technology of China\\
\textsuperscript{4}Institute of Artificial Intelligence (TeleAI), China Telecom\qquad
\textsuperscript{5}Gamma Robotics ($\gamma$)\par
}
\par\vspace{4pt}
{\normalfont\fontsize{10}{12}\selectfont\texttt{lingfenli9-c@my.cityu.edu.hk},\quad  \texttt{shuanqiu@cityu.edu.hk}
}
\end{minipage}}

\counterwithout{theorem}{section}

\makeatletter
\let\c@proposition\c@motproposition
\makeatother

\runningtitle{Reading the Flow: Likelihood-Guided Action Sampling for Vision-Language-Action Models}

\newsavebox{\releaseTableBox}
\newcommand{\fitreleasetable}[2]{\sbox{\releaseTableBox}{#2}\ifdim\wd\releaseTableBox>#1\relax
    \resizebox{#1}{!}{\usebox{\releaseTableBox}}\else
    \usebox{\releaseTableBox}\fi
}

\begin{abstract}
State-of-the-art vision-language-action (VLA) models increasingly adopt a mixture-of-transformers (MoT) architecture, combining a large vision-language backbone with a lightweight flow-based action expert. By reusing cached observation features, the action expert can efficiently generate multiple candidate action chunks, enabling test-time scaling through candidate selection. However, accurately ranking these candidates with minimal additional overhead remains a key challenge for practical deployment.
We introduce a likelihood-guided action sampling framework that derives two scoring criteria directly from the velocity field of a frozen action expert. Likelihood scoring ranks candidate actions according to their policy likelihood, while likelihood-ratio scoring compares the same candidates with direct visual attention enabled and blocked. The blocked condition induces an implicit negative distribution without requiring negative action generation. Across the evaluated benchmarks and VLA policies, our framework achieves the highest task success rates among the compared methods at matched candidate budgets, without auxiliary verifier training or external perception models. Beyond test-time scaling, we further leverage likelihood-guided sampling to improve initial data collection for online reinforcement learning. On the evaluated task, experiments show that this strategy accelerates subsequent online RL training.
\end{abstract}

\begin{document}
\maketitle
\begingroup
\renewcommand{\thefootnote}{}\NoHyper
\footnotetext{\begin{tabular}[t]{@{}l@{}}
\textsuperscript{\textdagger}Corresponding author.
\end{tabular}}\endNoHyper
\endgroup

\section{Introduction}
State-of-the-art vision-language-action (VLA) models increasingly adopt a mixture-of-transformers (MoT) architecture that combines a large vision-language backbone with a lightweight flow-based action expert~\cite{black2024pi0,black2025pi05,cai2026xiaomi0,guo2026xiaomi1,physicalintelligence2026pi07}. The backbone encodes camera observations, language instructions, and robot context, while the action expert generates continuous action chunks through iterative flow integration. Reusing cached observation features allows the action expert to generate multiple action candidates from a single backbone pass, enabling test-time scaling without much inference overhead.

Generating more action candidates improves policy performance only if a selector can reliably identify promising actions. Practical deployment additionally requires low selection overhead. Existing selectors largely fall into two categories. The first relies on task-specific value functions or demonstration-based evaluators~\cite{nakamoto2024vgps,kwok2025robomonkey,yang2025taco}, which require additional training for target tasks and thus increase the cost of adapting to new tasks. The second adopts verifier-free contrastive selection, comparing candidate actions against negative actions~\cite{jang2026mgselect,wu2025pcd,nguyen2026sdn}. Although it avoids evaluator training, this approach incurs additional inference costs from negative action generation and external visual grounding models.
Task-specific training and additional inference costs constrain the practical deployment of existing selectors. This raises a natural question: \textit{Can a frozen flow-based policy itself provide reliable action-ranking signals at low computational cost?} Such a capability would enable efficient candidate selection across tasks without training auxiliary evaluators, generating explicit negative actions, or introducing external perception models.

We address this question with a likelihood-guided action sampling framework for MoT-based VLAs. We adopt policy likelihood as a model-native selection criterion, motivated by the intuition that higher-likelihood actions are more likely to align with successful imitation trajectories, potentially mitigating compounding errors. Since flow-based experts expose velocity predictions rather than tractable action likelihoods, we derive a likelihood score from time-weighted flow matching errors with a noise energy correction. Under ideal flow matching conditions, this score recovers action log likelihood up to a constant. Based on this formulation, we develop two complementary methods. \emph{Likelihood Scoring} ranks candidates under full observation conditioning, while \emph{Likelihood-Ratio Scoring} compares each candidate's residuals before and after blocking direct visual attention. The latter measures direct visual support against an implicit negative distribution without generating negative actions. Both methods reuse the frozen policy and cached observation features, avoiding auxiliary selector training~\cite{yang2025taco,kwok2025robomonkey}, external DINO/SAM inference~\cite{wu2025pcd,nguyen2026sdn}, and repeated image prefill~\cite{wu2025pcd,nguyen2026sdn,jang2026mgselect}.

We evaluate frozen $\pi_0$ and $\pi_{0.5}$ policies on LIBERO-Long~\cite{liu2023libero}, SimplerEnv-WidowX~\cite{li2024simpler}, and ten challenging RoboTwin 2.0 tasks~\cite{chen2025robotwin}. On LIBERO-Long, likelihood scoring improves $\pi_0$ success from $87.07\%$ to $89.93\%$, while likelihood-ratio scoring raises $\pi_{0.5}$ success from $94.53\%$ to $96.60\%$. Likelihood-ratio scoring further improves success by 11.80 and 5.40 percentage points on SimplerEnv and RoboTwin, respectively. Our method also achieves substantially lower latency than SDN~\cite{nguyen2026sdn} at the same candidate count, while its single-probe configuration approaches TACO's latency without task-specific network training~\cite{yang2025taco}.

We further apply likelihood-guided sampling to online reinforcement learning, such as DSRL~\cite{wagenmaker2025dsrl}, which learns a task-specific noise-space policy while keeping the VLA frozen. To address insufficient successful experience during sparse-reward warmup, our method collects higher-quality initial replay data without changing subsequent training. Experiments on the evaluated task demonstrate faster online RL, extending our framework beyond test-time scaling.
Our contributions are summarized as follows:
\begin{itemize}[itemsep=7pt]
    \item We introduce likelihood-guided action sampling for MoT-based VLAs, enabling efficient candidate selection directly from a frozen flow-based action expert without additional training, external perception models, or explicit negative action generation.

    \item We derive a likelihood score that recovers action log likelihood up to a constant by combining time-weighted flow matching errors with a noise-energy correction. Building on this result, we provide a unified algorithm for computing both likelihood and likelihood-ratio scores. 

    \item We evaluate the framework across multiple VLA policies and simulation benchmarks, demonstrating task-success improvements with favorable inference efficiency. We further show that likelihood-guided warmup accelerates online reinforcement learning.
\end{itemize}

\section{Related Work}
\vspace{3pt}
\noindent\textbf{VLA architectures and action generation.}
VLA models leverage large-scale robot data and vision-language pretraining to map visual observations and language instructions to robot actions~\cite{brohan2022rt1,brohan2023rt2,kim2024openvla,kim2025finetuningvisionlanguageactionmodelsoptimizing,oneill2023openx,khazatsky2024droid,zhao2025cotvla,wu2025momanipvla,li2025crayonrobo,huang2025roboground,ji2025robobrain}. Autoregressive policies generate discrete action tokens with explicit probabilities~\cite{kim2024openvla,pertsch2025fast}, whereas diffusion policies generate continuous actions through iterative denoising~\cite{chi2023diffusionpolicy,octo2024,liu2025rdt,reuss2024mdt,wen2025tinyvla,ho2020ddpm,song2021sde}. Recent architectures combine large vision-language backbones with specialized continuous-action experts~\cite{black2024pi0,black2025pi05,cai2026xiaomi0,guo2026xiaomi1,physicalintelligence2026pi07,physicalintelligence2025pi06star,nvidia2025grootn1,li2024cogact,shukor2025smolvla}. In particular, MoT-based VLAs use lightweight flow-based experts to generate multiple action chunks. However, their velocity field outputs do not expose explicit action probabilities, making likelihood-based evaluation nontrivial.

\vspace{3pt}
\noindent\textbf{Test-time scaling for VLA models.}
Recent methods generate multiple candidates and select among them using learned evaluators. V-GPS trains a language-conditioned Q-function via offline reinforcement learning~\cite{nakamoto2024vgps}, RoboMonkey learns a VLM-based verifier from synthetic preferences~\cite{kwok2025robomonkey}, and TACO estimates demonstration support using a Coin-Flipping Network (CFN) fitted to policy features~\cite{yang2025taco}. Other approaches exploit visual or distributional contrasts. MG-Select~\cite{jang2026mgselect} compares action-token distributions under full and masked inputs, which is not directly applicable to flow-based action experts. PCD~\cite{wu2025pcd} compares original and object-masked observations, and SDN~\cite{nguyen2026sdn} uses SAM2-based visual masking and smoothness-based selection. In contrast, our framework reuses the frozen action expert and cached observation features for both candidate generation and likelihood-guided ranking. It requires neither auxiliary evaluator training nor external perception models, while its visual contrast score evaluates the same candidates under full and blocked visual attention, without explicitly generating negative actions.

\vspace{3pt}
\noindent\textbf{Connection between flow residuals and likelihood.}
Flow matching and rectified flow learn continuous transport through velocity regression~\cite{lipman2022flowmatching,liu2022rectifiedflow,wang2025flowram}, but their residuals do not directly yield action likelihoods. Prior work has explored denoising-based likelihood proxies~\cite{clark2023zeroshot,li2023diffusionclassifier}, connections between weighted denoising objectives and evidence lower bounds (ELBOs)~\cite{kingma2023elbo}, and flow-loss ratios for policy optimization~\cite{mcallister2025fpo}.
Building on the heat-flow identity~\cite{kong2023information}, we derive a residual-based score that recovers candidate action log-likelihood up to a constant, enabling candidate ranking with a frozen policy and no additional training.

\begin{figure*}[t]
\centering
\includegraphics[width=1.0\linewidth,keepaspectratio]{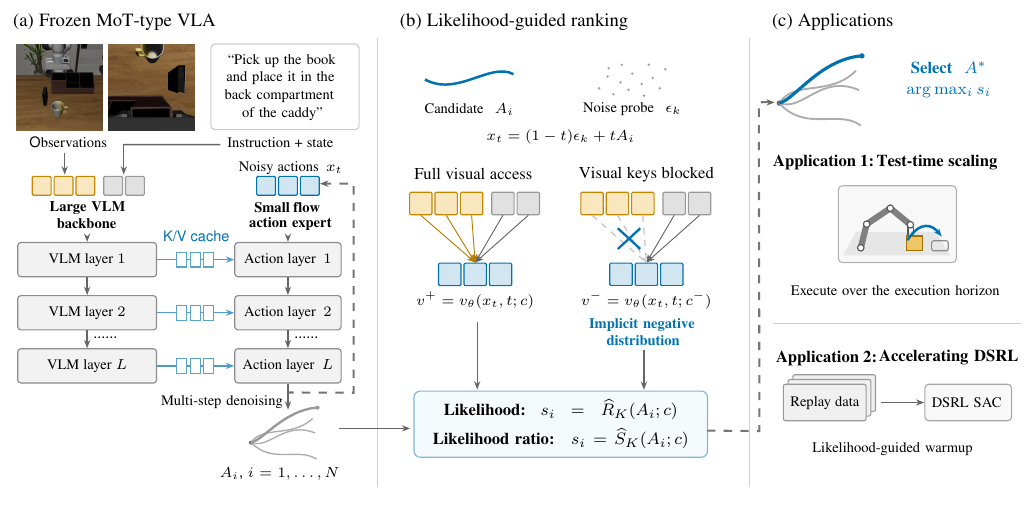}
\caption{\textbf{Likelihood-guided sampling with a MoT-type VLA.} (a) The VLM backbone and action expert interact through joint attention, reusing cached observation keys and values for generation and scoring. (b) Velocity probes score the same candidates under full or visual-key-blocked attention, yielding likelihood or likelihood-ratio scores without generating negative actions. \textcolor[HTML]{E69F00}{Orange}, \textcolor{black!55}{gray}, and \textcolor[HTML]{0072B2}{blue} tokens denote visual context, nonvisual context, and actions. (c) The selected chunk is executed during deployment or used to collect replay data during DSRL warmup.}
\label{fig:sampling-framework}
\end{figure*}

\section{Method}
We propose a likelihood-guided action sampling framework for frozen MoT-based VLAs. Through a generate-score-select procedure, it reshapes the distribution of executed actions without modifying the underlying policy.
We primarily investigate its use for test-time scaling and further extend the framework to reinforcement learning warmup. Figure~\ref{fig:sampling-framework} illustrates the overall framework.

\subsection{Likelihood-Guided Sampling Framework}
Given a context $c=(I_1,\dots,I_M,l,q)$, consisting of camera images $I_{1:M}$, a language instruction $l$, and robot state $q$, the action expert generates an action chunk by iterative flow integration. At each integration step, it predicts a velocity $v_\theta(x,t;c)$, where $x$ denotes the current noisy action chunk and $t$ is the flow time. Integrating the predicted velocities yields the action generator $f_\theta(c;z)$, which maps an initial Gaussian noise sample $z$ to a final action chunk $A$~\cite{chen2018neuralode,grathwohl2018ffjord}. We generate $N$ candidates $A_i=f_\theta(c;z_i)$ from initial noise samples $z_{1:N}$. Each candidate has a prediction horizon $H$ and action dimension $d_{\mathrm{act}}$, and is flattened into $A_i\in\mathbb R^d$, where $d=H d_{\mathrm{act}}$, for scoring. The highest-scoring candidate is selected for execution.

We consider two complementary ranking criteria. \emph{Likelihood Scoring} favors candidates with high policy likelihood, while \emph{Likelihood-Ratio Scoring} favors those whose likelihood is more strongly supported by direct visual information. We detail the two scoring methods below.

\subsection{Likelihood Scoring}

Policy likelihood provides a model-native criterion for identifying action chunks supported by the frozen policy. To estimate this likelihood from velocity predictions, we follow the flow matching formulation of $\pi_0$~\cite{black2024pi0} and consider a linear interpolation between Gaussian noise $\epsilon$ and a candidate action chunk $A$:
\begin{equation}
    x_t=(1-t)\epsilon+tA,\quad
    u=A-\epsilon,\quad
    \epsilon\sim\mathcal N(0,I_d).
    \label{eq:path}
\end{equation}
Here, $t\in[0,1]$ denotes the flow time, with $x_t$ evolving from Gaussian noise at $t=0$ to the target action at $t=1$, and $u$ is the corresponding target velocity. We measure the discrepancy between the predicted and target velocities using the full-chunk squared residual:
\begin{equation}
    \ell(A,t,\epsilon;c)
    =\|v_\theta(x_t,t;c)-u\|^2.
    \label{eq:full-residual}
\end{equation}
Conditional flow matching minimizes the expected squared residual over the training distribution~\cite{lipman2022flowmatching}. At the optimum, the learned velocity field equals the conditional mean velocity:
\begin{equation}
    v_\theta(x,t;c)
    =\mathbb E\!\left[
    A-\epsilon\,\middle|\,
    (1-t)\epsilon+tA=x,\ c
    \right],
    \label{eq:conditional-mean-velocity}
\end{equation}
where $A\sim p(\cdot\mid c)$ and $\epsilon\sim\mathcal N(0,I_d)$ are independently sampled.

\vspace{3pt}
\noindent\textbf{Likelihood Score.}
Our objective is to rank candidate actions $A_{1:N}$ according to their policy likelihood. However, directly averaging flow matching residuals does not generally preserve likelihood-based rankings. To obtain a likelihood-consistent score, we introduce a time-dependent weight $w(t)=t/(1-t)$ and a noise-energy correction, yielding the \emph{likelihood score}:
\begin{equation}
    R(A;c)
    =-\int_0^1 w(t)\,
    \mathbb E_\epsilon
    \left[
    \ell(A,t,\epsilon;c)-\|\epsilon\|^2
    \right]\,\mathrm dt.
    \label{eq:positive-score}
\end{equation}
The noise baseline $\|\epsilon\|^2$ ensures a finite full-time integral under the conditions in Appendix~\ref{app:likelihood}. The following theorem connects this score to action likelihood.

\begin{theorem}[Likelihood-consistent candidate ranking]
\label{thm:positive-likelihood}
Suppose that $v_\theta$ equals the exact conditional mean velocity induced by $p(\cdot\mid c)$, and that the conditional action density is strictly positive. Under the technical conditions specified in Appendix~\ref{app:likelihood}, the likelihood score satisfies
\begin{equation}
    R(A;c)
    =\log p(A\mid c)-d+\frac d2\log(2\pi e).
    \label{eq:positive-likelihood}
\end{equation}
Consequently, for any finite candidate pool, we have $\arg\max_i R(A_i;c)=\arg\max_i p(A_i\mid c)$.
\end{theorem}

\begin{proof}
See Appendix~\ref{app:likelihood}.
\end{proof}

We estimate $R(A;c)$ using $K$ i.i.d. time-noise pairs $(t_k,\epsilon_k)$, with $t_k\sim\mathrm{Uniform}(0,1)$ and $\epsilon_k\sim\mathcal N(0,I_d)$. These pairs are independent of candidate generation and shared across all candidates. Specifically, we define
\begin{align}
    r_i(t,\epsilon)
    &=-w(t)\left[
    \ell(A_i,t,\epsilon;c)-\|\epsilon\|^2
    \right],\\
    \widehat R_K(A_i;c)
    &=\frac{1}{K}\sum_{k=1}^{K}r_i(t_k,\epsilon_k).
    \label{eq:positive-estimator}
\end{align}
The selected candidate is
\begin{equation*}
    i^*=\arg\max_{i\in\{1,\dots,N\}}
    \widehat R_K(A_i;c).
\end{equation*}

\subsection{Likelihood-Ratio Scoring}
Higher policy likelihood does not necessarily imply higher task success. This motivates us to consider not only the policy's likelihood preference but also how well candidate actions are supported by the current task observation. In VLA models, action-to-vision attention tends to focus on localized visual information relevant to precise motor control, whereas vision-language prefilling captures semantic information~\cite{liu2025vlapruner,feng2026grids,wang2025specprune,xiao2025avavla}. This suggests that direct visual attention provides additional scene-specific cues for action selection. We therefore favor candidates whose likelihood is more strongly supported by direct visual attention.

\vspace{3pt}
\noindent\textbf{Implicit negative distribution through visual-key blocking.}
To isolate the contribution of direct visual conditioning, we introduce a blocked condition $c^-$ obtained by blocking action-token attention to visual keys while retaining the original observation cache. Let $c$ denote the full observation condition. The corresponding velocity fields are
\begin{equation}
\begin{aligned}
    v^+(x,t;c)&=v_\theta(x,t;c),\\
    v^-(x,t;c)&=v_\theta(x,t;c^-).
\end{aligned}
\label{eq:cache-intervention}
\end{equation}
Under $c^-$, action tokens cannot directly attend to visual tokens but retain access to other nonvisual tokens. Importantly, these tokens may still contain visual information acquired during the original multimodal prefill, since the observation cache remains unchanged. Thus, visual-key blocking suppresses direct visual access while preserving indirect visual context. Both fields score the same noisy candidate without generating negative actions.

Applying the likelihood score in Eq.~\eqref{eq:positive-score} to the two conditions and subtracting the resulting scores cancels the common noise baseline. This yields the score:
{\small
\begin{equation}
\begin{aligned}
    S(A;c)
    =R(A;c)-R(A;c^-)=\int_0^1 w(t)\,
    \mathbb E_\epsilon\big[
    \ell(A,t,\epsilon;c^-)
    -\ell(A,t,\epsilon;c)
    \big]\,\mathrm dt.
\end{aligned}
\label{eq:contrast-score}
\end{equation}
}
A higher $S(A;c)$ indicates a larger increase in weighted velocity reconstruction error when direct visual access is blocked, suggesting that the candidate benefits more from direct visual conditioning. This provides a visually informed ranking criterion complementary to absolute policy likelihood.

To establish the theoretical interpretation of this residual contrast, let $p^+(\cdot\mid c)=p(\cdot\mid c)$ denote the full-condition action distribution. The flow of the blocked velocity field $v^-$ induces the \emph{implicit negative distribution} $p^-(\cdot\mid c)$. We evaluate this field on existing candidates without sampling from $p^-$.
The following theorem shows that the residual contrast recovers the log-likelihood ratio between these distributions when both velocity fields satisfy the ideal conditional flow matching condition.

\begin{theorem}[Likelihood-ratio-consistent candidate ranking]
\label{thm:density-ratio}
Suppose that $v^+$ and $v^-$ are the exact conditional mean velocity fields induced by $p^+(\cdot\mid c)$ and $p^-(\cdot\mid c)$, respectively, and that both action densities are strictly positive. Under the technical conditions in Appendix~\ref{app:contrast}, we have
\begin{equation}
    S(A;c)=\log\frac{p^+(A\mid c)}{p^-(A\mid c)}.
    \label{eq:density-ratio}
\end{equation}
Consequently, maximizing $S(A;c)$ selects the candidate with the highest likelihood ratio in any finite candidate pool.
\end{theorem}

\begin{proof}
See Appendix~\ref{app:contrast}.
\end{proof}

Theorem~\ref{thm:density-ratio} provides a likelihood-ratio interpretation of the residual contrast: under ideal conditional flow matching, it measures the relative support for an action under full visual access versus the blocked condition. Therefore, we call $S(A;c)$ the \emph{likelihood-ratio score}. In practice, visual-key blocking defines the blocked velocity field, but does not guarantee that it satisfies the ideal conditional mean velocity assumption. We therefore use the resulting score as a practical ranking criterion motivated by the theoretical interpretation above, and evaluate its effectiveness empirically.
For finite-sample estimation, we use the same $K$ i.i.d. time-noise pairs across both conditions and all candidates:
\begin{align}
    g_i(t,\epsilon;c)
    &=w(t)\big[
    \ell(A_i,t,\epsilon;c^-)
    -\ell(A_i,t,\epsilon;c)
    \big],\\
    \widehat S_K(A_i;c)
    &=\frac{1}{K}\sum_{k=1}^{K}
    g_i(t_k,\epsilon_k;c).
    \label{eq:contrast-estimator}
\end{align}

\begin{algorithm}[t]
\caption{Likelihood-Guided Action Sampling}
\label{alg:likelihood-sampling}
\small
\begin{algorithmic}[1]
\Require Flow-based action expert $v_\theta$, context $c$, candidate count $N$, probe count $K$, mode $m\in\{\mathrm{Likelihood},\mathrm{Ratio}\}$
\State Prefill the VLM backbone with $c$ and cache its keys and values
\State Sample initial noises $z_{1:N}$ and generate candidates $A_{1:N}$ by integrating $v_\theta(\cdot,t;c)$
\State Draw $K$ i.i.d. pairs $(t_k,\epsilon_k)$ from $\mathrm{Uniform}(0,1)\otimes\mathcal N(0,I_d)$
\For{$i=1,\ldots,N$}
    \State $s_i\gets 0$
    \For{$k=1,\ldots,K$}
        \State $x\gets(1-t_k)\epsilon_k+t_kA_i$
        \State $u\gets A_i-\epsilon_k$
        \State $v^+\gets v_\theta(x,t_k;c)$
        \If{$m=\mathrm{Likelihood}$}
            \State $g\gets-\|v^+-u\|^2$
        \Else
            \State $v^-\gets v_\theta(x,t_k;c^-)$
            \State $g\gets\|v^--u\|^2-\|v^+-u\|^2$
        \EndIf
        \State $s_i\gets s_i+w(t_k)g/K$
    \EndFor
\EndFor
\State \Return $A_{\arg\max_i s_i}$
\end{algorithmic}
\end{algorithm}

Algorithm~\ref{alg:likelihood-sampling} summarizes the unified sampling procedure. The algorithm omits the candidate-independent noise baseline $\|\epsilon\|^2$ in likelihood mode, as it does not affect candidate ranking. After candidate generation, the cached observation features and shared probes are reused to compute either $\widehat R_K$ or $\widehat S_K$. Likelihood-ratio scoring also evaluates the blocked velocity field, contrasting the same candidates against the implicit negative distribution without generating additional actions. The highest-scoring candidate is finally selected for execution.

\subsection{Compute Accounting}
\label{sec:compute-accounting}

For $N$ action candidates, $J$ denoising steps, and $K$ scoring probes, the serial inference time per replanning step for likelihood scoring can be approximated as
{\small
\begin{align}
    T(N,J,K)\approx{}&
    T_{\mathrm{pre}}
    +NJ\,T_{\mathrm{suf}}^{\mathrm{gen}}
    +NK\,T_{\mathrm{suf}}^{\mathrm{score}}
    +T_{\mathrm{sel}},
    \label{eq:compute-accounting}
\end{align}
}
Here, $T_{\mathrm{pre}}$ denotes the shared observation-prefill time, $T_{\mathrm{suf}}^{\mathrm{gen}}$ and $T_{\mathrm{suf}}^{\mathrm{score}}$ denote the per-pass inference times for candidate generation and scoring, respectively, and $T_{\mathrm{sel}}$ accounts for probe construction and candidate selection. Since both stages use the same frozen action expert, we have $T_{\mathrm{suf}}^{\mathrm{gen}}\approx T_{\mathrm{suf}}^{\mathrm{score}}\approx T_{\mathrm{suf}}$. Neglecting the relatively small selection overhead, the total serial inference time becomes $T_{\mathrm{pre}}+N(J+K)T_{\mathrm{suf}}$ for likelihood scoring and $T_{\mathrm{pre}}+N(J+2K)T_{\mathrm{suf}}$ for likelihood-ratio scoring, which requires an additional blocked-field evaluation for each probe. Actual latency may differ due to batching effects. We report measured latency in Section~\ref{sec:latency}.

\subsection{Accelerating DSRL}
\label{sec:method-applications}
Beyond test-time scaling, likelihood-guided action sampling can also improve the initial data collected for reinforcement learning. DSRL~\cite{wagenmaker2025dsrl} learns a task-specific noise-space policy $\pi_\psi(\cdot\mid c)$ to optimize the return of a frozen VLA generator. Before actor-critic training, DSRL performs a warmup stage to collect initial replay data. Under sparse task rewards, a low warmup success rate may result in insufficient successful experience for effective early learning. To address this issue, we incorporate likelihood-guided sampling into the warmup stage to improve the quality of the initial replay data, while leaving the subsequent DSRL training procedure unchanged.

For each warmup query, we independently sample Gaussian noises $z_i\sim\mathcal N(0,I)$ and generate $N$ candidate action chunks $A_i=f_\theta(c;z_i)$. Likelihood scoring selects the candidate with the highest estimated likelihood:
\begin{equation}
    i^*=\argmax_{1\leq i\leq N}\widehat R_K(A_i;c),
    \label{eq:dsrl-warmup-selection}
\end{equation}
yielding the selected noise-action pair $(z^*,A^*)=(z_{i^*},A_{i^*})$. Alternatively, $\widehat S_K(A_i;c)$ can replace $\widehat R_K(A_i;c)$ if it improves warmup trajectory success.
The selected action chunk $A^*$ is then executed over the prescribed execution horizon, and the resulting transition $(c,z^*,r,c')$ is stored in the replay buffer, where $r$ denotes the reward over the execution horizon and $c'$ is the next context. After the warmup budget is exhausted, the original DSRL Soft Actor-Critic (SAC) procedure uses the collected replay data to train the noise-space actor $\pi_\psi$. During subsequent interaction, the actor samples $z\sim\pi_\psi(\cdot\mid c)$, which is passed to the frozen generator to produce $A=f_\theta(c;z)$. Policy learning and interaction follow the original DSRL procedure.

\section{Experiments}
\label{sec:deployment}
We evaluate likelihood-guided action sampling for VLA models.
We first compare task success across three benchmarks, followed by ablations of the scoring horizon, probe-time configurations, and candidate budgets. We then measure inference latency and investigate whether likelihood-guided sampling can accelerate online reinforcement learning when used for DSRL warmup.

\subsection{Evaluation Setup}

\vspace{3pt}
\noindent\textbf{Benchmarks and policies.}
Our evaluation covers both long-horizon single-arm manipulation and coordinated bimanual control. We evaluate frozen $\pi_0$~\cite{black2024pi0} and $\pi_{0.5}$~\cite{black2025pi05} on the ten LIBERO-Long tasks~\cite{liu2023libero}, $\pi_0$ on four SimplerEnv-WidowX tasks~\cite{li2024simpler}, and $\pi_{0.5}$ on ten challenging RoboTwin 2.0 tasks~\cite{chen2025robotwin}.

\vspace{3pt}
\noindent\textbf{Baselines and evaluation protocol.}
We compare single-sample execution ($N=1$), PCD~\cite{wu2025pcd}, SDN~\cite{nguyen2026sdn}, TACO~\cite{yang2025taco}, and our likelihood and likelihood-ratio scoring methods with $N\in\{8,16\}$ candidates. Our methods require no task-specific training and use $K=4$ Gaussian probes shared across candidates. For $\pi_{0.5}$ on LIBERO-Long, we use two probes at each of $t=0.2$ and $t=0.8$. All other settings use four probes at $t=0.5$. The scores are computed over the execution horizon and physical action dimensions. At each replanning step, candidate ranking reuses the observation cache of the frozen VLA policy, and the selected action chunk is executed over the prescribed execution horizon.
For likelihood-ratio scoring, the full and blocked evaluations use the same noisy candidates and probes.
Section~\ref{sec:ablations} investigates the effects of scoring configurations, while Section~\ref{sec:latency} compares inference costs. Further implementation details are provided in Appendix~\ref{app:eval-protocol}.

\subsection{Main Results}
Table~\ref{tab:overall-results} summarizes the performance of the two scoring criteria across the evaluated benchmarks. Our framework achieves the highest mean success rate among the compared methods in all four benchmark-policy settings at both candidate budgets. The preferred scoring criterion varies across settings, highlighting the complementary strengths of likelihood and likelihood-ratio scoring.

\begin{table*}[!htbp]
\caption{\textbf{Overall success rates (\%) across the evaluated benchmarks and policies}. Values are mean $\pm$ sample standard deviation across independent policy sampling seeds: three seeds evaluated on the 50 initial states per task for LIBERO-Long, three on the 24 scenes per task for SimplerEnv, and four on the 50 scenes per task for RoboTwin. \textbf{Bold} indicates the highest mean in each benchmark column within each $N\in\{8,16\}$ group. Parentheses indicate the improvement over single-sample execution ($N=1$). Both proposed methods use $K=4$ Gaussian probes. Full task-level results are provided in Appendix~\ref{app:detailed-results}.}
\label{tab:overall-results}
\centering
\small
\setlength{\tabcolsep}{4pt}
\newcommand{\overallresultstabular}{\begin{tabular}{@{}cl lll >{\columncolor{white}[\tabcolsep][0pt]}l@{}}
\toprule
$N$ & Method & \multicolumn{2}{c}{LIBERO-Long} & SimplerEnv & RoboTwin 2.0 \\
\cmidrule(lr){3-4}
 & & $\pi_0$ & $\pi_{0.5}$ & $\pi_0$ & $\pi_{0.5}$ \\
\midrule
1 & Single Sample & $87.07\,\stddev{0.81}$ & $94.53\,\stddev{0.31}$ & $45.14\,\stddev{2.17}$ & $48.5\,\stddev{0.81}$ \\
\midrule
\multirow{5}{*}{$8$} & PCD~\cite{wu2025pcd} & $85.67\,\stddev{2.05}$ & $95.67\,\stddev{1.81}$ & $48.61\,\stddev{1.20}$ & $49.1\,\stddev{0.93}$ \\
 & SDN~\cite{nguyen2026sdn} & $88.40\,\stddev{0.72}$ & $95.40\,\stddev{0.20}$ & $48.26\,\stddev{2.17}$ & $49.6\,\stddev{1.51}$ \\
 & TACO~\cite{yang2025taco} & $88.27\,\stddev{0.92}$ & $96.40\,\stddev{0.53}$ & $51.39\,\stddev{0.60}$ & $50.9\,\stddev{1.50}$ \\
 & \cellcolor{oursblue}Likelihood Scoring & \cellcolor{oursblue}$\mathbf{89.93}\,\stddev{0.64}\;(\uparrow 2.86)$ & \cellcolor{oursblue}$96.13\,\stddev{0.42}$ & \cellcolor{oursblue}$48.96\,\stddev{1.04}$ & \cellcolor{oursblue}$50.5\,\stddev{2.11}$ \\
 & \cellcolor{oursblue}Likelihood-Ratio Scoring & \cellcolor{oursblue}$88.00\,\stddev{2.55}$ & \cellcolor{oursblue}$\mathbf{96.60}\,\stddev{0.72}\;(\uparrow 2.07)$ & \cellcolor{oursblue}$\mathbf{54.86}\,\stddev{4.70}\;(\uparrow 9.72)$ & \cellcolor{oursblue}$\mathbf{52.7}\,\stddev{1.70}\;(\uparrow 4.20)$ \\
\midrule
\multirow{5}{*}{$16$} & PCD~\cite{wu2025pcd} & $86.20\,\stddev{1.22}$ & $95.53\,\stddev{0.90}$ & $46.18\,\stddev{5.74}$ & $49.3\,\stddev{0.83}$ \\
 & SDN~\cite{nguyen2026sdn} & $88.07\,\stddev{1.10}$ & $96.07\,\stddev{0.42}$ & $48.96\,\stddev{3.76}$ & $51.5\,\stddev{1.86}$ \\
 & TACO~\cite{yang2025taco} & $88.67\,\stddev{0.50}$ & $96.13\,\stddev{0.81}$ & $53.47\,\stddev{1.59}$ & $49.9\,\stddev{1.39}$ \\
 & \cellcolor{oursblue}Likelihood Scoring & \cellcolor{oursblue}$\mathbf{89.07}\,\stddev{0.61}\;(\uparrow 2.00)$ & \cellcolor{oursblue}$95.87\,\stddev{0.99}$ & \cellcolor{oursblue}$53.12\,\stddev{3.76}$ & \cellcolor{oursblue}$50.3\,\stddev{0.63}$ \\
 & \cellcolor{oursblue}Likelihood-Ratio Scoring & \cellcolor{oursblue}$86.60\,\stddev{1.25}$ & \cellcolor{oursblue}$\mathbf{96.60}\,\stddev{0.69}\;(\uparrow 2.07)$ & \cellcolor{oursblue}$\mathbf{56.94}\,\stddev{1.59}\;(\uparrow 11.80)$ & \cellcolor{oursblue}$\mathbf{53.9}\,\stddev{1.42}\;(\uparrow 5.40)$ \\
\bottomrule
\end{tabular}}
\sbox{\overallresultsbox}{\overallresultstabular}
\fitreleasetable{\linewidth}{\overallresultstabular}
\end{table*}

\vspace{3pt}
\noindent\textbf{LIBERO-Long.}
For $\pi_0$, likelihood scoring achieves the best result, increasing success from $87.07\%$ to $89.93\%$ with $N=8$. It also outperforms likelihood-ratio scoring at both candidate budgets. In contrast, likelihood-ratio scoring performs best for $\pi_{0.5}$, reaching $96.60\%$ with both $N=8$ and $N=16$, slightly above TACO's $96.40\%$ and $96.13\%$, respectively, and the $94.53\%$ single-sample baseline. Thus, likelihood scoring performs better for $\pi_0$, while likelihood-ratio scoring further benefits $\pi_{0.5}$ in LIBERO-Long.

\vspace{3pt}
\noindent\textbf{More challenging evaluation settings.}
LIBERO-Long has relatively high single-sample success rates, leaving less room for improvement. We therefore further evaluate our methods on SimplerEnv-WidowX and RoboTwin 2.0, where the lower single-sample success rates provide a more challenging setting for candidate selection (Table~\ref{tab:overall-results}). Likelihood-ratio scoring achieves the strongest results on both benchmarks. With $N=16$, it improves SimplerEnv success from $45.14\%$ to $56.94\%$ and RoboTwin success from $48.5\%$ to $53.9\%$, corresponding to gains of $11.80$ and $5.40$ percentage points, respectively. These configurations also surpass both SDN and TACO at the same candidate budget. Moreover, the $N=16$ likelihood-ratio configuration improves over single-sample execution on all four SimplerEnv tasks and all ten RoboTwin tasks. Across both benchmarks, likelihood-ratio scoring consistently outperforms likelihood scoring at the evaluated candidate budgets.

The stronger performance of likelihood-ratio scoring on SimplerEnv and RoboTwin suggests that policy likelihood alone may not capture all the information relevant to successful action selection. Compared with LIBERO-Long, these benchmarks involve greater object and scene variation~\cite{jiang2026benchmarking}, potentially increasing the importance of grounding actions in the current visual observation. In addition, a larger gap between demonstration and evaluation distributions may weaken the effectiveness of likelihood-based ranking alone. By contrasting the velocity predictions under full and blocked visual access, likelihood-ratio scoring favors candidates whose predictions rely more strongly on scene-specific visual information. This provides a possible explanation for its improved performance in these settings.

\begin{figure}[t!]
\centering
\includegraphics[width=0.6\linewidth,keepaspectratio]{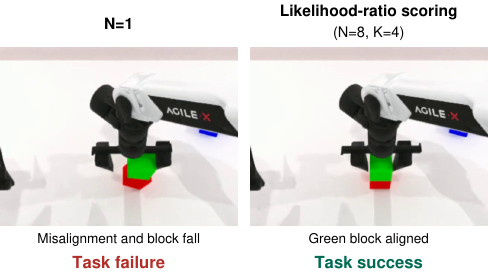}
\caption{\textbf{Stack Blocks Three on RoboTwin}. From the same initial state, N1 rotates the green block during release, while likelihood-ratio scoring ($N=8$, $K=4$) keeps it aligned above the red base. The complete sequence appears in Appendix Fig.~\ref{fig:stack-blocks-three-case}.}
\label{fig:stack-blocks-placement}
\end{figure}

Figure~\ref{fig:stack-blocks-placement} shows a qualitative example from Stack Blocks Three, which requires arranging three blocks into a stable tower. From the same initial state, single-sample execution misaligns the second block during release, causing it to fall beside the base, whereas likelihood-ratio scoring selects an aligned action sequence that successfully completes the tower. With $N=8$ and $K=4$, likelihood-ratio scoring improves the success rate from $53.5\%$ to $67.0\%$, demonstrating its benefits for precise manipulation.
For deployment, the best scoring choice depends on target scenarios.
Likelihood scoring may be preferable when target scenes resemble those in the training data, whereas likelihood-ratio scoring may be better suited to greater scene variation requiring stronger visual grounding.

\subsection{Ablation Studies}
\label{sec:ablations}

\vspace{3pt}
\noindent\textbf{Scoring horizon.}
Although the theoretical identities Eq.~(\ref{eq:positive-likelihood}) and Eq.~(\ref{eq:density-ratio}) apply to the complete action chunk, only its initial portion is executed before replanning. Table~\ref{tab:ablation-horizon-main} compares scoring over the 20 executed steps against scoring over the full 50-step prediction horizon. The shorter horizon achieves higher success in six of the eight configurations. Notably, $\pi_{0.5}$ likelihood-ratio scoring reaches $96.60\%$ at both candidate budgets, compared with $95.27\%$ and $94.67\%$ under full-horizon scoring. This suggests that scoring the unexecuted action tail may introduce misleading signals that impair the selection of actions within the execution horizon. We therefore restrict scoring to the execution horizon in our main experiments.

\begin{table}[!t]
\caption{\textbf{Scoring-horizon ablation on LIBERO-Long.} Both policies predict 50-step chunks and execute the first 20 steps. Scores are computed over seven physical action coordinates. Bold indicates the highest mean success rates (\%) in each row.}
\label{tab:ablation-horizon-main}
\centering
\small
\begin{tabular*}{\linewidth}{@{\extracolsep{\fill}}ccccc@{}}
\toprule
Policy & Score & $N$ & $H_{\mathrm{score}}=20$ & $H_{\mathrm{score}}=50$ \\
\midrule
$\pi_0$ & Likelihood Scoring & 8 & $\mathbf{89.93}\,\stddev{0.64}$ & $89.13\,\stddev{0.90}$ \\
$\pi_0$ & Likelihood Scoring & 16 & $\mathbf{89.07}\,\stddev{0.61}$ & $87.53\,\stddev{0.81}$ \\
$\pi_0$ & Likelihood-Ratio Scoring & 8 & $\mathbf{88.00}\,\stddev{2.55}$ & $86.93\,\stddev{4.83}$ \\
$\pi_0$ & Likelihood-Ratio Scoring & 16 & $86.60\,\stddev{1.25}$ & $\mathbf{86.67}\,\stddev{1.94}$ \\
\midrule
$\pi_{0.5}$ & Likelihood Scoring & 8 & $\mathbf{96.13}\,\stddev{0.42}$ & $95.40\,\stddev{0.20}$ \\
$\pi_{0.5}$ & Likelihood Scoring & 16 & $95.87\,\stddev{0.99}$ & $\mathbf{96.13}\,\stddev{1.14}$ \\
$\pi_{0.5}$ & Likelihood-Ratio Scoring & 8 & $\mathbf{96.60}\,\stddev{0.72}$ & $95.27\,\stddev{0.70}$ \\
$\pi_{0.5}$ & Likelihood-Ratio Scoring & 16 & $\mathbf{96.60}\,\stddev{0.69}$ & $94.67\,\stddev{0.83}$ \\
\bottomrule
\end{tabular*}
\end{table}

\begin{table}[!htbp]
\caption{\textbf{Probe-time sensitivity on LIBERO-Long.} L and LR denote likelihood and likelihood-ratio scoring, respectively. Bold indicates the highest mean success rates (\%) within each row.}
\label{tab:ablation-probe-times-h20}
\centering
\small
\setlength{\tabcolsep}{4pt}
\begin{tabular*}{\linewidth}{@{\extracolsep{\fill}}cccccc@{}}
\toprule
\multicolumn{6}{l}{Single-probe configurations ($K=1$)} \\
\midrule
Policy & Score & $N$ & $t=0.2$ & $t=0.5$ & $t=0.8$ \\
\midrule
$\pi_0$ & L & 8 & $\mathbf{90.40}\,\stddev{0.53}$ & $88.13\,\stddev{1.72}$ & $87.87\,\stddev{1.10}$ \\
$\pi_0$ & L & 16 & $\mathbf{88.87}\,\stddev{0.42}$ & $88.60\,\stddev{0.53}$ & $88.73\,\stddev{2.61}$ \\
$\pi_0$ & LR & 8 & $85.53\,\stddev{1.03}$ & $\mathbf{86.67}\,\stddev{1.53}$ & $86.33\,\stddev{3.11}$ \\
$\pi_0$ & LR & 16 & $85.27\,\stddev{1.81}$ & $\mathbf{88.13}\,\stddev{1.15}$ & $87.87\,\stddev{1.50}$ \\
$\pi_{0.5}$ & L & 8 & $95.60\,\stddev{1.44}$ & $\mathbf{95.73}\,\stddev{0.76}$ & $95.07\,\stddev{0.81}$ \\
$\pi_{0.5}$ & L & 16 & $\mathbf{95.80}\,\stddev{0.35}$ & $94.47\,\stddev{0.70}$ & $95.13\,\stddev{1.10}$ \\
$\pi_{0.5}$ & LR & 8 & $94.47\,\stddev{0.99}$ & $95.80\,\stddev{0.35}$ & $\mathbf{96.33}\,\stddev{0.23}$ \\
$\pi_{0.5}$ & LR & 16 & $94.47\,\stddev{0.31}$ & $\mathbf{96.07}\,\stddev{1.17}$ & $94.73\,\stddev{0.64}$ \\
\midrule
\multicolumn{6}{l}{Four-probe configurations ($K=4$)} \\
\midrule
Policy & Score & $N$ & $0.5\times4$ & $\{0.2,0.4,0.6,0.8\}$ & $\{0.2,0.8\}$ (two each) \\
\midrule
$\pi_0$ & L & 8 & $\mathbf{89.93}\,\stddev{0.64}$ & $88.33\,\stddev{0.83}$ & $88.73\,\stddev{1.50}$ \\
$\pi_0$ & L & 16 & $89.07\,\stddev{0.61}$ & $\mathbf{89.93}\,\stddev{1.63}$ & $88.13\,\stddev{0.83}$ \\
$\pi_0$ & LR & 8 & $\mathbf{88.00}\,\stddev{2.55}$ & $86.60\,\stddev{1.56}$ & $86.27\,\stddev{1.42}$ \\
$\pi_0$ & LR & 16 & $86.60\,\stddev{1.25}$ & $\mathbf{87.53}\,\stddev{2.02}$ & $86.27\,\stddev{1.29}$ \\
$\pi_{0.5}$ & L & 8 & $95.60\,\stddev{0.87}$ & $95.07\,\stddev{0.46}$ & $\mathbf{96.13}\,\stddev{0.42}$ \\
$\pi_{0.5}$ & L & 16 & $95.33\,\stddev{1.15}$ & $95.67\,\stddev{0.50}$ & $\mathbf{95.87}\,\stddev{0.99}$ \\
$\pi_{0.5}$ & LR & 8 & $95.13\,\stddev{0.12}$ & $95.87\,\stddev{0.46}$ & $\mathbf{96.60}\,\stddev{0.72}$ \\
$\pi_{0.5}$ & LR & 16 & $95.67\,\stddev{1.14}$ & $95.13\,\stddev{0.23}$ & $\mathbf{96.60}\,\stddev{0.69}$ \\
\bottomrule
\end{tabular*}
\end{table}

\vspace{3pt}
\noindent\textbf{Probe-time sensitivity.}
Table~\ref{tab:ablation-probe-times-h20} compares single- and four-probe configurations. With four probes, $\pi_{0.5}$ favors the two-time allocation at $t=0.2$ and $0.8$. For $\pi_0$, fixed-time probing performs best at $N=8$, while probing at four time points performs best at $N=16$. Repeating probes at a fixed time reduces variability from noise sampling, whereas distributing them across times changes which parts of the residual signal contribute to ranking. Neither broader time coverage nor more probes consistently improves success. Nevertheless, multiple $\pi_0$ likelihood-scoring configurations outperform all three baselines in mean success at both candidate budgets, indicating that the gains are not confined to one configuration.

\begin{table}[!t]
\caption{\textbf{Candidate-budget scaling on five RoboTwin 2.0 tasks.} Success rates (\%) for $\pi_{0.5}$ with likelihood (L) and likelihood-ratio (LR) scoring.}
\label{tab:robotwin-likelihood-scaling-main}
\centering
\small
\begin{tabular*}{\linewidth}{@{\extracolsep{\fill}}*{11}{c}@{}}
\toprule
$N$ & \multicolumn{2}{c}{\makecell{Handover\\Block}} & \multicolumn{2}{c}{\makecell{Hanging\\Mug}} & \multicolumn{2}{c}{\makecell{Place\\Fan}} & \multicolumn{2}{c}{\makecell{Turn\\Switch}} & \multicolumn{2}{c}{\makecell{Place Bread\\Skillet}} \\
\cmidrule(lr){2-3}\cmidrule(lr){4-5}\cmidrule(lr){6-7}\cmidrule(lr){8-9}\cmidrule(lr){10-11}
 & L & LR & L & LR & L & LR & L & LR & L & LR \\
\midrule
\scalingbudget{1} & \multicolumn{2}{c}{\meanstd{$35.0$}{6.22}} & \multicolumn{2}{c}{\meanstd{$30.5$}{3.79}} & \multicolumn{2}{c}{\meanstd{$69.5$}{5.00}} & \multicolumn{2}{c}{\meanstd{$53.5$}{1.00}} & \multicolumn{2}{c}{\meanstd{$62.2$}{4.25}} \\
\scalingbudget{8} & \meanstd{$34.5$}{9.98} & \meanstd{$39.0$}{5.77} & \meanstd{$30.5$}{3.42} & \meanstd{$33.0$}{2.58} & \meanstd{$72.0$}{4.00} & \meanstd{$66.0$}{7.83} & \meanstd{$55.0$}{2.58} & \meanstd{$54.0$}{2.31} & \meanstd{$67.3$}{5.77} & \meanstd{$62.2$}{6.12} \\
\scalingbudget{16} & \meanstd{$35.0$}{5.03} & \meanstd{$45.5$}{8.85} & \meanstd{$31.5$}{5.97} & \meanstd{$33.5$}{4.43} & \meanstd{$74.5$}{5.00} & \meanstd{$74.0$}{3.27} & \meanstd{$54.5$}{3.42} & \meanstd{$57.0$}{2.58} & \meanstd{$67.9$}{4.82} & \meanstd{$64.8$}{3.49} \\
\scalingbudget{24} & \meanstd{$35.0$}{3.46} & \meanstd{$45.0$}{2.58} & \meanstd{$29.5$}{5.51} & \meanstd{$31.0$}{3.83} & \meanstd{$66.5$}{8.54} & \meanstd{$75.5$}{2.52} & \meanstd{$51.5$}{4.43} & \meanstd{$54.5$}{1.91} & \meanstd{$70.4$}{5.40} & \meanstd{$63.3$}{2.89} \\
\scalingbudget{32} & \meanstd{$32.5$}{7.72} & \meanstd{$39.0$}{4.76} & \meanstd{$33.5$}{5.26} & \meanstd{$34.5$}{3.42} & \meanstd{$71.5$}{9.00} & \meanstd{$76.0$}{5.16} & \meanstd{$52.5$}{2.52} & \meanstd{$58.5$}{4.43} & \meanstd{$64.8$}{6.74} & \meanstd{$63.3$}{8.33} \\
\bottomrule
\end{tabular*}
\end{table}

\vspace{3pt}
\noindent\textbf{Candidate-budget scaling.}
Table~\ref{tab:robotwin-likelihood-scaling-main} studies five RoboTwin tasks with $N$ ranging from 1 to 32.
For moderate candidate budgets ($N\leq16$), increasing the candidate budget generally improves success, although some task-criterion combinations exhibit fluctuations.
Beyond $N=16$, gains become less consistent. Such non-monotonic behavior is consistent with observations in previous studies~\cite{nakamoto2024vgps,kwok2025robomonkey,wang2023selfconsistency}, where larger candidate pools do not guarantee higher success rates.
Despite these fluctuations, likelihood-ratio scoring exhibits a clear overall scaling trend on Hanging Mug, Turn Switch, and Place Fan as the candidate budget increases.
Additional ablation results are provided in Appendix~\ref{app:ablations}.

\subsection{Inference Latency Analysis}
\label{sec:latency}
\begin{figure}[!t]
\centering
\includegraphics[width=0.5\linewidth,keepaspectratio]{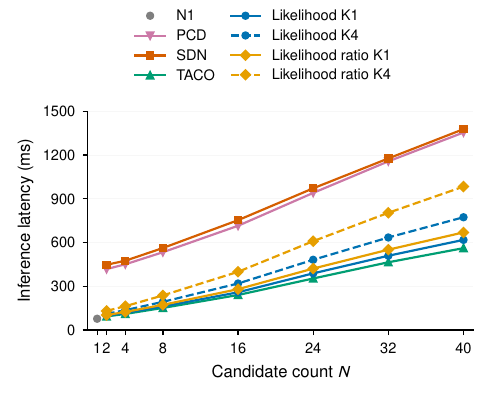}
\caption{\textbf{Inference latency for $\pi_{0.5}$ on one RTX 4090.} Mean latency over ten LIBERO-Long task requests. K1/K4 denote probe counts. Values and timing settings appear in Appendix Table~\ref{tab:latency-candidates-n2-n40}.}
\label{fig:latency-vs-N}
\end{figure}

Figure~\ref{fig:latency-vs-N} compares the total inference latency of different methods using $\pi_{0.5}$, including observation prefill, candidate generation, scoring, and selection. Single-sample execution takes $76.7\,\mathrm{ms}$. With $N=8$ and $K=4$, likelihood and likelihood-ratio scoring take $192.8\,\mathrm{ms}$ and $236.7\,\mathrm{ms}$, respectively, compared with $562.0\,\mathrm{ms}$ for SDN and $150.9\,\mathrm{ms}$ for TACO. Reducing the probe count to $K=1$ lowers the latency of our two methods to $161.3\,\mathrm{ms}$ and $172.2\,\mathrm{ms}$, respectively. The additional cost of likelihood-ratio scoring comes from evaluating both velocity fields.
Unlike PCD and SDN, our method constructs an implicit negative distribution by blocking direct visual attention. It reuses the existing candidates and observation cache, avoiding the additional VLM backbone prefill, negative action generation, and external DINO/SAM inference.
Unlike TACO, it requires neither demonstration feature extraction nor task-specific CFN training, performing candidate selection directly with the frozen policy.
Overall, our method trades additional inference computation for improved task success.
Appendix~\ref{app:latency-details} provides a detailed latency breakdown and success-latency curves.

\subsection{Likelihood-Guided Sampling for DSRL}
\label{sec:dsrl}
\begin{figure}[!t]
\centering
\includegraphics[width=0.5\linewidth,keepaspectratio]{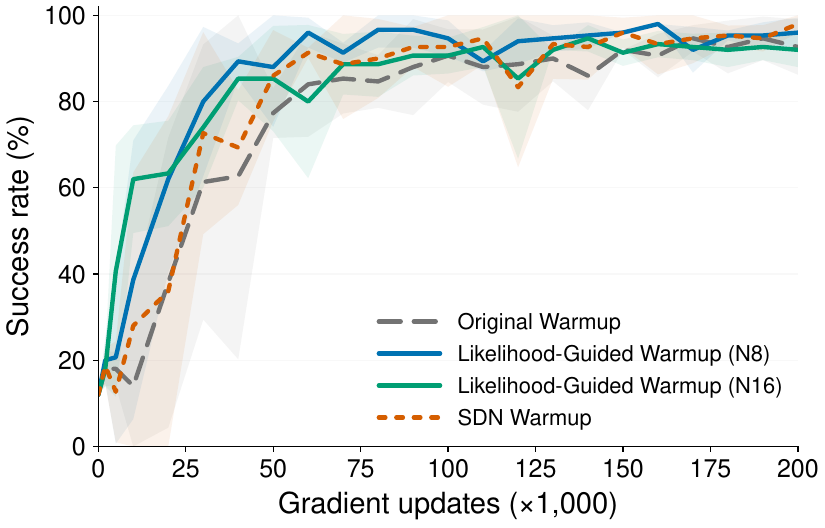}
\caption{\textbf{DSRL learning after a 500-query warmup.} Original Warmup, Likelihood-Guided Warmup (N8), Likelihood-Guided Warmup (N16), and SDN Warmup on the cream-cheese-to-tray task. The N8 and N16 likelihood-guided variants use $K=1$ and $K=4$ probes. SDN uses N8. Curves summarize three training seeds, with bands showing $\pm1$ sample standard deviation. Curves are shown without smoothing.}
\label{fig:dsrl-warmup}
\end{figure}

Likelihood-guided sampling can also improve the initial data collected for reinforcement learning. We evaluate this application with DSRL~\cite{wagenmaker2025dsrl}, which learns a task-specific noise-space policy through a frozen VLA generator. As described in Section~\ref{sec:method-applications}, our method selects warmup actions to initialize the replay buffer, while leaving subsequent DSRL training unchanged.
Following the $\pi_0$ experiments in DSRL~\cite{wagenmaker2025dsrl}, we evaluate the LIBERO cream-cheese-to-tray task. We compare the original warmup ($N=1$) with likelihood-guided warmup. Both use a warmup threshold of 500 action-query transitions.
Figure~\ref{fig:dsrl-warmup} compares original warmup, two likelihood-guided variants, and SDN warmup over three seeds and 200k gradient updates. The quantitative analysis below focuses on likelihood-guided warmup with $N=8$ and $K=1$.
At 10k updates, likelihood-guided warmup achieves a mean success rate of $38.7\%$, compared with $14.0\%$ for the original warmup. At 200k updates, the rates reach $96.0\%$ and $92.7\%$, respectively. Although likelihood-guided warmup adds $60.69\,\mathrm{s}$ to data collection, its mean success curve reaches $80\%$ at 30k updates, half the 60k updates required by the original warmup. Including warmup but excluding evaluation time, the training times to these checkpoints are 23.22 and 39.40 minutes, corresponding to a $1.70\times$ speedup.
These results demonstrate the value of likelihood-guided sampling for DSRL warmup, extending the framework beyond test-time scaling.

\section{Conclusion}
This paper proposes likelihood-guided action sampling for test-time scaling of frozen MoT-type VLAs. By reusing the action expert's velocity field and observation cache, the framework ranks candidate chunks without an auxiliary verifier or perception models. We have derived residual-based likelihood and likelihood-ratio identities under ideal flow matching conditions, motivating two practical scoring criteria. Experiments on three manipulation benchmarks demonstrate improved task success without task-specific verifier training. The two criteria offer complementary choices across policies and tasks, while candidate-budget experiments show that additional inference computation can improve success within practical budgets, with task-dependent gains. The same framework improves warmup data collection and accelerates DSRL on the evaluated task.

{\small
\bibliographystyle{ieeenat_fullname}
\bibliography{reference}
}
\onecolumn
\appendix
\raggedbottom
\begin{center}
{\LARGE\bfseries Supplementary Material\par}
\end{center}
\vspace{0.5em}
\section*{Contents}
\begingroup
\hypersetup{hidelinks}
\normalsize
\renewcommand{\arraystretch}{1.45}
\setlength{\tabcolsep}{0pt}
\noindent\begin{tabular*}{\textwidth}{@{}p{3.6em}l@{\extracolsep{\fill}}r@{}}
\multicolumn{2}{@{}l}{\bfseries\hyperref[app:theory]{\makebox[2.2em][l]{\ref*{app:theory}}Proofs of Theorems}} & \bfseries\pageref{app:theory} \\
\hspace*{1.1em}\hyperref[app:likelihood]{\ref*{app:likelihood}} & \hyperref[app:likelihood]{Likelihood Scoring} & \pageref{app:likelihood} \\
\hspace*{1.1em}\hyperref[app:contrast]{\ref*{app:contrast}} & \hyperref[app:contrast]{Likelihood-Ratio Scoring} & \pageref{app:contrast} \\
\hspace*{1.1em}\hyperref[app:taco-likelihood]{\ref*{app:taco-likelihood}} & \hyperref[app:taco-likelihood]{Equivalence Between Ideal TACO and Maximum-Likelihood Selection} & \pageref{app:taco-likelihood} \\
\addlinespace[6pt]
\multicolumn{2}{@{}l}{\bfseries\hyperref[app:eval-protocol]{\makebox[2.2em][l]{\ref*{app:eval-protocol}}Experimental Setup}} & \bfseries\pageref{app:eval-protocol} \\
\hspace*{1.1em}\hyperref[app:benchmarks]{\ref*{app:benchmarks}} & \hyperref[app:benchmarks]{Benchmarks} & \pageref{app:benchmarks} \\
\hspace*{1.1em}\hyperref[app:policies]{\ref*{app:policies}} & \hyperref[app:policies]{VLA Models} & \pageref{app:policies} \\
\hspace*{1.1em}\hyperref[app:deployment-details]{\ref*{app:deployment-details}} & \hyperref[app:deployment-details]{Deployment Details} & \pageref{app:deployment-details} \\
\hspace*{1.1em}\hyperref[app:sdn-taco]{\ref*{app:sdn-taco}} & \hyperref[app:sdn-taco]{Baselines} & \pageref{app:sdn-taco} \\
\addlinespace[6pt]
\multicolumn{2}{@{}l}{\bfseries\hyperref[app:detailed-results]{\makebox[2.2em][l]{\ref*{app:detailed-results}}Detailed Experimental Results}} & \bfseries\pageref{app:detailed-results} \\
\addlinespace[6pt]
\multicolumn{2}{@{}l}{\bfseries\hyperref[app:ablations]{\makebox[2.2em][l]{\ref*{app:ablations}}Additional Ablations}} & \bfseries\pageref{app:ablations} \\
\addlinespace[6pt]
\multicolumn{2}{@{}l}{\bfseries\hyperref[app:latency-details]{\makebox[2.2em][l]{\ref*{app:latency-details}}Detailed Inference Latency}} & \bfseries\pageref{app:latency-details} \\
\hspace*{1.1em}\hyperref[app:latency-total]{\ref*{app:latency-total}} & \hyperref[app:latency-total]{Total Latency Measurement} & \pageref{app:latency-total} \\
\hspace*{1.1em}\hyperref[app:robotwin-success-latency]{\ref*{app:robotwin-success-latency}} & \hyperref[app:robotwin-success-latency]{Success-Latency Tradeoff} & \pageref{app:robotwin-success-latency} \\
\hspace*{1.1em}\hyperref[app:latency-stages]{\ref*{app:latency-stages}} & \hyperref[app:latency-stages]{Stage-Level Latency} & \pageref{app:latency-stages} \\
\addlinespace[6pt]
\multicolumn{2}{@{}l}{\bfseries\hyperref[app:dsrl]{\makebox[2.2em][l]{\ref*{app:dsrl}}Detailed Experimental Results for DSRL}} & \bfseries\pageref{app:dsrl} \\
\addlinespace[6pt]
\multicolumn{2}{@{}l}{\bfseries\hyperref[app:generalized-ratio]{\makebox[2.2em][l]{\ref*{app:generalized-ratio}}A More General Likelihood-Ratio Framework}} & \bfseries\pageref{app:generalized-ratio}
\end{tabular*}
\endgroup

\clearpage

\section{Proofs of Theorems}
\label{app:theory}
We first connect the flow residual to policy likelihood, then extend the argument to likelihood-ratio scoring. Finally, we explain the relation between maximum-likelihood selection and ideal TACO counting. Throughout, norms are Euclidean norms over the full action chunk, and the interpolation runs from noise at $t=0$ to action at $t=1$.

\Needspace{5\baselineskip}
\subsection{Likelihood Scoring}
\label{app:likelihood}
\vspace{3pt}
\noindent\textbf{Proof of Theorem~\ref{thm:positive-likelihood}.}
Fix the context $c$ and write $p(A)=p(A\mid c)$ to simplify notation. As in Theorem~\ref{thm:positive-likelihood}, assume that $p$ is strictly positive and that the velocity field is the exact conditional mean velocity for this density. We also assume finite second moments and the smoothness and decay needed for differentiation and integration by parts.

For a fixed candidate $A$, the flow interpolation is $x_t=tA+(1-t)\epsilon$, with $\epsilon\sim\mathcal N(0,I_d)$. Dividing by $t$ gives
\begin{equation*}
 y=\frac{x_t}{t}=A+\sqrt{s}\epsilon,\qquad
 s=\left(\frac{1-t}{t}\right)^2.
\end{equation*}
Thus $y$ is the candidate perturbed by Gaussian noise of variance $s$. We compare its distribution with the distribution obtained by applying the same corruption to actions drawn from the policy:
\begin{align}
 q_s^A(y)&=\mathcal N(y;A,sI_d),\\
 h_s(y)&=\int p(B)\mathcal N(y;B,sI_d)\,\mathrm dB.
\end{align}
Here $B$ is an integration variable representing a policy action. The first density is centered on the fixed candidate, while the second averages over the policy's action distribution. Their KL divergence is
\begin{equation*}
 D_s(A)=\operatorname{KL}(q_s^A\|h_s).
\end{equation*}
This auxiliary quantity connects the flow residual to the policy density at $A$.

Let $B\sim p(\cdot\mid c)$ be a policy action and $Z\sim\mathcal N(0,I_d)$ an independent noise vector. Their interpolation is $X_t=tB+(1-t)Z$. The ideal conditional flow matching velocity is the conditional mean of its target velocity:
\begin{equation*}
 v_\theta(x_t,t;c)
 =\mathbb E[B-Z\mid X_t=x_t,c].
\end{equation*}
Since $Z=(X_t-tB)/(1-t)$, the target can be written as $B-Z=(B-X_t)/(1-t)$. Therefore,
\begin{equation*}
v_\theta(x_t,t;c)
=\frac{\mathbb E[B\mid X_t=x_t,c]-x_t}{1-t}
=\frac{m_s(y)-x_t}{1-t}.
\end{equation*}
The second equality follows from $y=x_t/t$, since conditioning on $X_t=x_t$ is equivalent to conditioning on $B+\sqrt{s}Z=y$. Thus $m_s(y)=\mathbb E[B\mid B+\sqrt{s}Z=y,c]$ is the posterior mean action under the policy.

For the fixed candidate and its probe, $x_t=tA+(1-t)\epsilon$ and $u=A-\epsilon$. Subtracting this target from the ideal velocity gives
\begin{equation}
\begin{aligned}
v_\theta(x_t,t;c)-u
 &=\frac{m_s(y)-x_t}{1-t}-(A-\epsilon)\\
 &=\frac{m_s(y)-tA-(1-t)\epsilon-(1-t)A+(1-t)\epsilon}{1-t}\\
 &=\frac{m_s(y)-A}{1-t}.
\end{aligned}
\label{eq:velocity-residual-identity}
\end{equation}
The gradients of the two log densities are
\begin{equation*}
 \nabla_y\log h_s(y)=\frac{m_s(y)-y}{s},\quad
 \nabla_y\log q_s^A(y)=\frac{A-y}{s}.
\end{equation*}
Subtracting the two gradients cancels $y$:
\begin{equation*}
\begin{aligned}
\nabla_y\log q_s^A(y)-\nabla_y\log h_s(y)
 &=\frac{A-y}{s}-\frac{m_s(y)-y}{s}\\
 &=\frac{A-m_s(y)}{s}\\
 &=-\frac{1-t}{s}\,[v_\theta(x_t,t;c)-u].
\end{aligned}
\end{equation*}
The last equality uses the velocity-residual identity in Eq.~\eqref{eq:velocity-residual-identity}. Moreover, sampling $y\sim q_s^A$ is equivalent to sampling $\epsilon\sim\mathcal N(0,I_d)$ and setting $y=A+\sqrt{s}\epsilon$. Hence
\begin{equation*}
\begin{aligned}
I_s(A)
 &:=\mathbb E_{y\sim q_s^A}
 \bigl[\|\nabla_y\log q_s^A(y)-\nabla_y\log h_s(y)\|^2\bigr]\\
 &=\frac{1}{s^2}\,
 \mathbb E_{y\sim q_s^A}\bigl[\|A-m_s(y)\|^2\bigr]\\
 &=\frac{(1-t)^2}{s^2}\,
 \mathbb E_\epsilon\bigl[\|v_\theta(x_t,t;c)-(A-\epsilon)\|^2\bigr]\\
 &=\frac{t^4}{(1-t)^2}\,
 \mathbb E_\epsilon\bigl[\ell(A,t,\epsilon;c)\bigr].
\end{aligned}
\end{equation*}
In the last step, $s=(1-t)^2/t^2$ gives $(1-t)^2/s^2=t^4/(1-t)^2$, and the squared velocity residual is precisely $\ell(A,t,\epsilon;c)$.

The Gaussian heat-flow identity, Eq.~(7) in \cite{lyu2009scorematching} (see also Eq.~(4) in \cite{kong2023information}), states that $\partial_sD_s(A)=-I_s(A)/2$. Using $\mathrm ds/\mathrm dt=-2(1-t)/t^3$, we obtain
\begin{equation}
 \frac{\mathrm d}{\mathrm dt}D_{s(t)}(A)
 =\frac{t}{1-t}\,
 \mathbb E_\epsilon\bigl[\ell(A,t,\epsilon;c)\bigr].
 \label{eq:kl-fisher-derivative}
\end{equation}
The weight $w(t)=t/(1-t)$ makes the weighted residual equal to the derivative of $D_{s(t)}(A)$.

We first establish the two endpoint limits used to evaluate the integral:
\begin{align}
 D_s(A)&\longrightarrow0 &&\text{as }s\to\infty,\\
 D_s(A)+\tfrac d2\log(2\pi e s)&\longrightarrow-\log p(A)
 &&\text{as } s\rightarrow 0^+.
 \label{eq:kl-endpoints}
\end{align}
The high-noise limit follows directly from convexity of KL divergence and the finite second moment:
\begin{equation*}
 0\leq D_s(A)\leq
 \mathbb E_{B\sim p}\bigl[\operatorname{KL}\bigl(\mathcal N(A,sI_d)\|\mathcal N(B,sI_d)\bigr)\bigr]
 =\frac{\mathbb E\bigl[\|A-B\|^2\bigr]}{2s}\xrightarrow{s\to\infty}0.
\end{equation*}
For the low-noise limit, expanding the Gaussian entropy gives
\begin{equation*}
 D_s(A)+\tfrac d2\log(2\pi e s)
 =-\mathbb E_\epsilon\bigl[\log h_s(A+\sqrt{s}\epsilon)\bigr]
 \xrightarrow{} -\log p(A).
\end{equation*}
Here Gaussian smoothing gives $h_s(A+\sqrt{s}\epsilon) \to p(A)$.

We can now calculate $R(A;c)$ directly from its definition. Here $d$ denotes the flattened action-chunk dimension. Since $w(t)=t/(1-t)$ and $\epsilon\sim\mathcal N(0,I_d)$ has $\mathbb E_\epsilon\bigl[\|\epsilon\|^2\bigr]=d$,
\begin{equation*}
\begin{aligned}
 R(A;c)
 &=-\int_0^1 w(t)\,
 \mathbb E_\epsilon\bigl[\ell(A,t,\epsilon;c)-\|\epsilon\|^2\bigr]\,\mathrm dt\\
 &=-\int_0^1\left[
 \frac{t}{1-t}\mathbb E_\epsilon\bigl[\ell(A,t,\epsilon;c)\bigr]
 -\frac{t\,d}{1-t}
 \right]\,\mathrm dt\\
 &=-\int_0^1\left[
 \frac{\mathrm d}{\mathrm dt}D_{s(t)}(A)-\frac{t\,d}{1-t}
 \right]\,\mathrm dt.
\end{aligned}
\end{equation*}
The last equality substitutes Eq.~\eqref{eq:kl-fisher-derivative} into the first term. We keep both terms in the same integrand so their endpoint divergences cancel. Using $-t/(1-t)=1-1/(1-t)$, we obtain the antiderivative
\begin{equation*}
 R(A;c)=-\left[D_{s(t)}(A)+d\log(1-t)+t\,d\right]_{t=0}^{t=1}.
\end{equation*}
Here the bracket is evaluated using one-sided limits of the combined expression. At $t\downarrow0$, we have $s(t)\to\infty$, so all three terms tend to zero. At $t\uparrow1$, the low-noise limit and $\log s(t)=2\log(1-t)-2\log t$ give
\begin{equation*}
\begin{aligned}
\lim_{t\uparrow1}\left[D_{s(t)}(A)+d\log(1-t)+td\right]
&=\lim_{t\uparrow1}\left[D_{s(t)}(A)+\tfrac d2\log s(t)+d\log t+td\right]\\
&=-\log p(A)+d-\tfrac d2\log(2\pi e).
\end{aligned}
\end{equation*}
Under absolute integrability of the corrected weighted residual, this yields
\begin{equation}
\label{like-indentity}
 R(A;c)=\log p(A\mid c)-d+\tfrac d2\log(2\pi e).
\end{equation}
The final two terms are identical for every candidate. Maximizing $R$ therefore selects the highest-likelihood candidate, proving Theorem~\ref{thm:positive-likelihood}.\hfill\qedsymbol

\vspace{3pt}
\noindent\textbf{Comparison with prior work.}
Table~\ref{tab:prior-work-formulations} summarizes related formulations to highlight the differences.
\begin{table*}[!htbp]
\caption{\textbf{Comparison of related formulations.} For diffusion, $z_t=\alpha_t x+\sigma_t\epsilon$ and $\lambda_t=\log(\alpha_t^2/\sigma_t^2)$. 
For flow, $x_t=(1-t)\epsilon+tx$ and $\ell_\theta=\|v_\theta(x_t,t;c)-(x-\epsilon)\|^2$.
Here, $\kappa_t$ and $\rho(\lambda_t)$ denote the diffusion's timestep training weights.}
\label{tab:prior-work-formulations}
\centering
\begingroup
\footnotesize
\setlength{\tabcolsep}{4pt}
\renewcommand{\arraystretch}{1.0}
\begin{tabularx}{\linewidth}{@{}>{\raggedright\arraybackslash}p{0.17\linewidth}>{\raggedright\arraybackslash}p{0.09\linewidth}>{\raggedright\arraybackslash}p{0.45\linewidth}>{\raggedright\arraybackslash}X@{}}
\toprule
\textbf{Work / Model} & \textbf{Type} & \textbf{Score / Objective} & \textbf{Use and Type} \\
\midrule
Clark and Jaini~\cite{clark2023zeroshot}
& {\itshape Diffusion}
& $s(c;x)=-\mathbb E_{t,\epsilon}[\kappa_t\|x-x_\theta(z_t,t;c)\|^2]$
& Classifiers \\
\addlinespace[3pt]
Li et al.~\cite{li2023diffusionclassifier}
& {\itshape Diffusion}
& $s(c;x)=-\mathbb E_{t,\epsilon}[\|\epsilon-\epsilon_\theta(z_t,t;c)\|^2]$
& Classifiers \\
\addlinespace[3pt]
Kingma and Gao~\cite{kingma2023elbo}
& {\itshape Diffusion}
& $L(\theta;x)=\tfrac12\mathbb E_{t,\epsilon}[\rho(\lambda_t)(-\lambda'_t)\|\epsilon_\theta(z_t,\lambda_t)-\epsilon\|^2]$
& Training \\
\addlinespace[3pt]
FPO~\cite{mcallister2025fpo}
& {\itshape Flow}
& $r^{FPO}(\theta;a_t)=\exp[L_{\theta_{\rm old}}(a_t;c)-L_\theta(a_t;c)]$
& Training \\
\midrule
\rowcolor{oursblue}
\textbf{Ours}
& {\itshape Flow}
& $R(A;c)=-\int_0^1\!\frac{t}{1-t}\,\mathbb E_\epsilon[\ell_\theta(A,t,\epsilon;c)-\|\epsilon\|^2]\,\mathrm dt$
& Inference \\
\bottomrule
\end{tabularx}
\endgroup
\end{table*}

\Needspace{5\baselineskip}
\subsection{Likelihood-Ratio Scoring}
\label{app:contrast}
\vspace{3pt}
\noindent\textbf{Proof of Theorem~\ref{thm:density-ratio}.}
The likelihood-ratio result follows by applying the likelihood identity to the full and blocked conditions and taking their difference.
Under the additional assumptions on both fields, apply the likelihood identity in Eq.~(\ref{like-indentity}) to each induced density: $R(A;c)=\log p^+(A\mid c)-d+\tfrac d2\log(2\pi e)$ and $R(A;c^-)=\log p^-(A\mid c)-d+\tfrac d2\log(2\pi e)$. Taking the difference between the integrands before integration cancels the identical noise corrections, and absolute integrability gives $S(A;c)=R(A;c)-R(A;c^-)=\log[p^+(A\mid c)/p^-(A\mid c)]$. \hfill\qedsymbol

\subsection{Equivalence Between Ideal TACO and Maximum-Likelihood Selection}
\label{app:taco-likelihood}
TACO~\cite{yang2025taco} ranks candidates using a counter learned from downstream demonstrations. We retain this training setup and consider the ideal case in which the action policy has been fine-tuned to match the demonstration distribution. Let $p_D(A\mid c)$ denote the action density represented by these demonstrations, and write $p_\theta(A\mid c)=p(A\mid c)$ for the policy density. Under exact distribution matching, $p_\theta(A\mid c)=p_D(A\mid c)$, so ideal demonstration-density counting and policy-likelihood scoring rank the same candidate pool identically.

Following the CFN argument in TACO~\cite{yang2025taco}, consider a represented context-action pair $\chi=(c,A)$ occurring $M(\chi)>0$ times. Let $L$ denote the CFN output dimension. Each occurrence is assigned an independent Rademacher target $\xi_r\in\{-1,+1\}^L$, whose $L$ coordinates independently take values $-1$ and $+1$ with equal probability. If the empirical squared-error objective can be minimized independently at each represented pair, its optimum is
\begin{equation*}
 F^*(\chi)=\frac1{M(\chi)}\sum_{r=1}^{M(\chi)}\xi_r.
\end{equation*}
Zero means and independence cancel the cross terms, yielding the exact identity
\begin{equation}
 \frac1L\mathbb E_{\xi}\bigl[\|F^*(\chi)\|^2\bigr]
 =\frac{1}{L M(\chi)^2}\sum_{r=1}^{M(\chi)}\mathbb E\bigl[\|\xi_r\|^2\bigr]
 =\frac1{M(\chi)}.
 \label{eq:cfn-count-identity}
\end{equation}
The law of large numbers across independent output coordinates then gives the ideal CFN count
\begin{equation}
 C_{\mathrm{ideal}}(\chi)
 :=\lim_{L\to\infty}\frac{L}{\|F^*(\chi)\|^2}
 =M(\chi)\qquad\text{almost surely}.
 \label{eq:cfn-ideal-count}
\end{equation}
For a fixed context $c$, consider a finite candidate pool $\mathcal A$ with positive policy density. Write $M(A;c)=M((c,A))$ and $C(A;c)=C_{\mathrm{ideal}}((c,A))$ for its occurrence count and ideal CFN count, respectively. In the following, ideal density-based counting means Eq.~\eqref{eq:cfn-ideal-count} together with $M(A;c)=\alpha(c)p_D(A\mid c)$, where $p_D(A\mid c)$ denotes the probability density of action $A$ given context $c$ in the demonstration distribution used to train the counter, and $\alpha(c)>0$ is shared by all candidates.

\begin{proposition}[TACO-likelihood equivalence]
\label{thm:taco-likelihood}
Suppose TACO uses ideal density-based counting on demonstration data with conditional action density $p_D(\cdot\mid c)$. Suppose the VLA policy, after fine-tuning on demonstrations, matches this density on the candidate pool, i.e. $p_\theta(A\mid c)=p_D(A\mid c)$ for every $A\in\mathcal A$. Under the conditions of Theorem~\ref{thm:positive-likelihood}, TACO and maximum-likelihood selection are equivalent:
\begin{equation}
\begin{aligned}
\argmax_{A\in\mathcal A}C(A;c)
 &=\argmax_{A\in\mathcal A}p_D(A\mid c)\\
 &=\argmax_{A\in\mathcal A}p_\theta(A\mid c)\\
 &=\argmax_{A\in\mathcal A}R(A;c).
\end{aligned}
\label{eq:taco-ideal-equivalence}
\end{equation}
\end{proposition}

\begin{proof}
Ideal counting on the demonstrations gives $C(A;c)=\alpha(c)p_D(A\mid c)$. By the distribution-matching assumption, this equals $\alpha(c)p_\theta(A\mid c)$ for every candidate. Theorem~\ref{thm:positive-likelihood} gives $R(A;c)=\log p_\theta(A\mid c)-d+\tfrac d2\log(2\pi e)$. Since $\alpha(c)>0$ and the additive term is independent of $A$, all four criteria induce the same ordering.
\end{proof}

Proposition~\ref{thm:taco-likelihood} establishes a connection between two approaches to measuring demonstration support. TACO estimates this support using a separately trained counting network, whereas a policy fitted to the same demonstration distribution implicitly encodes it in its action density. Likelihood scoring can therefore recover the same selection preference directly from the frozen velocity field. Under these idealized conditions, CFN-based counting and likelihood scoring provide alternative means of optimizing the same objective. Our framework exploits the density already captured by the policy, eliminating the need for a separate task-specific counting network and its training. In practice, their rankings may differ because the policy density and learned counter approximate demonstration support differently. This connection establishes their shared theoretical motivation, while our experiments compare their practical selection performance and computational costs.

\section{Experimental Setup}
\label{app:eval-protocol}
\label{app:benchmarks-policies}
The experiments use the same frozen action generator for candidate generation and scoring. We describe the task suites and VLA models first, then specify the deployed scores and baseline implementations.

\Needspace{5\baselineskip}
\subsection{Benchmarks}
\label{app:benchmarks}
The three suites test complementary manipulation demands: extended sequences in LIBERO-Long, object placement in SimplerEnv-WidowX, and coordinated two-arm behavior in RoboTwin 2.0.

\vspace{3pt}
\noindent\textbf{LIBERO-Long.}
LIBERO~\cite{liu2023libero} evaluates language-conditioned manipulation with task-success predicates. We focus on LIBERO-Long because success rates on LIBERO-Spatial, LIBERO-Object, and LIBERO-Goal are already close to saturation with recent VLA policies, leaving limited room to evaluate gains from action selection. LIBERO-Long is a ten-task long-horizon subset of LIBERO-100. Its tasks combine dependent stages, such as placing multiple objects into a receptacle or operating an articulated object before placement. Table~\ref{tab:23_New_combined_transposed} reports the full results.

\vspace{3pt}
\noindent\textbf{SimplerEnv-WidowX.}
SIMPLER~\cite{li2024simpler} evaluates policies trained on real robot data in simulation, with attention to visual and control discrepancies. We use its WidowX-250 suite, corresponding to the BridgeData V2 setup. The four tasks are spoon placement on a towel, carrot placement on a plate, green-block stacking on a yellow block, and eggplant placement in a yellow basket. They test grounding, grasp acquisition, and placement across initial object configurations. Table~\ref{tab:simpler-widowx} reports the results.

\vspace{3pt}
\noindent\textbf{RoboTwin 2.0.}
RoboTwin 2.0~\cite{chen2025robotwin} provides simulated bimanual manipulation tasks, including handovers, articulated-object interactions, and multi-stage placement. We evaluate ten tasks in the clean setting: Handover Block, Hanging Mug, Put Cabinet, Scan Object, Stack Blocks Three, Place Bread Skillet, Place Fan, Click Bell, Turn Switch, and Lift Pot. The task set covers handovers, stacking, placement, object interactions, and bimanual lifting, with varying single-sample success rates. Table~\ref{tab:transposed_tasks} gives the full results.

\vspace{3pt}
\noindent\textbf{Evaluation Protocol.}
\label{app:comparison-boundaries}
Tables report success percentages as mean $\pm$ sample standard deviation across evaluation noise groups. Each noise group uses a distinct random seed for policy sampling while retaining the same evaluation scenes. All algorithms use the same noise seed and scene seed for fair evaluation. For LIBERO-Long, each policy is evaluated with three noise groups on the same 50 official initial states per task, giving 150 rollouts per task and 1,500 per method. For SimplerEnv, three groups each evaluate the same 24 scenes per task, giving 72 rollouts per task and 288 per method across the four tasks. For RoboTwin, four noise groups each evaluate the same fifty scene seeds (100-149). Place Bread Skillet excludes initialization-invalid seed 104 in every bank, giving 196 rollouts for that task and 200 for each of the other nine tasks, or 1,996 per method. Overall weights the ten tasks equally despite this difference in valid rollout counts. For all three suites, we compute task-level success within each group and summarize it across groups. To obtain Overall, we first average task success within each group and then report the mean and sample standard deviation of these group averages. The reported standard deviations describe variation across three noise groups for LIBERO-Long and SimplerEnv, and four for RoboTwin, conditional on these fixed scene sets.
Experiments on LIBERO-Long are conducted on an NVIDIA RTX 4090, while experiments on SimplerEnv and RoboTwin 2.0 are conducted on an NVIDIA RTX A6000.

\Needspace{5\baselineskip}
\subsection{VLA Models}
\label{app:policies}
On LIBERO-Long, we use the official OpenPI $\pi_0$ checkpoint\footnote{\href{https://console.cloud.google.com/storage/browser/openpi-assets/checkpoints/pi0_libero}{\nolinkurl{gs://openpi-assets/checkpoints/pi0_libero}}.}~\cite{black2024pi0} and the LeRobot $\pi_{0.5}$ checkpoint\footnote{\url{https://huggingface.co/lerobot/pi05_libero_finetuned_v044}.}~\cite{black2025pi05}. On SimplerEnv-WidowX, we use the INTACT Bridge-finetuned $\pi_0$ checkpoint\footnote{\url{https://huggingface.co/juexzz/INTACT-pi0-finetune-bridge}.}, while on RoboTwin 2.0, we use the benchmark's officially released $\pi_{0.5}$ checkpoint\footnote{\url{https://huggingface.co/datasets/TianxingChen/RoboTwin2.0/tree/main/cotrain_ckpt/Pi_05}.}.
We retain each checkpoint's native observation preprocessing, action normalization, and action denormalization procedures.
Candidate scoring uses the action dimensions corresponding to physical control over the execution horizon, excluding padded output dimensions. The VLM backbone and action expert remain frozen, including in the DSRL application, where learning updates a separate noise-space policy.

\subsection{Deployment Details}
\label{app:deployment-details}

\vspace{3pt}
\noindent\textbf{Deployment Configuration.}
The prediction horizon $H$ denotes the number of action steps generated per query, while the execution horizon $H_{\mathrm{exec}}$ specifies the number of steps executed before replanning. On LIBERO-Long, both $\pi_0$ and $\pi_{0.5}$ use $H=50$ and $H_{\mathrm{exec}}=20$. On SimplerEnv-WidowX, $\pi_0$ uses its native settings of $H=4$ and $H_{\mathrm{exec}}=4$. On RoboTwin 2.0, $\pi_{0.5}$ uses $H=50$ and $H_{\mathrm{exec}}=10$. All settings employ ten denoising updates per generated chunk. Flow scoring is restricted to the execution horizon and the $d_{\mathrm{act}}$ physical action coordinates, where $d_{\mathrm{act}}=7$ for LIBERO-Long and SimplerEnv-WidowX and $d_{\mathrm{act}}=14$ for RoboTwin 2.0.
For each policy-benchmark setting, the main probe-time allocation and scoring horizon are held fixed across candidate budgets. We do not separately optimize them for every $N$/$K$ combination. The ablations in Section~\ref{sec:ablations} show that the main settings are not uniformly optimal across the evaluated combinations.

\vspace{3pt}
\noindent\textbf{Score Computation.}
For deployment, we estimate the scores using $K$ independent standard Gaussian noise probes at specified times $t_k$. The main experiments use $K=4$. On LIBERO-Long, $\pi_0$ uses $t_k=0.5$ for all probes, whereas $\pi_{0.5}$ uses $(t_1,t_2,t_3,t_4)=(0.2,0.2,0.8,0.8)$. SimplerEnv and RoboTwin use $t_k=0.5$ for all probes. Section~\ref{sec:ablations} evaluates $K=1$ and alternative time allocations. Each probe is shared across candidates and between the full and blocked scoring paths. Defining $x_{ik}=(1-t_k)\epsilon_k+t_kA_i$ and $u_{ik}=A_i-\epsilon_k$, the deployed residuals are
\begin{equation}
 E_i^\pm=\frac{1}{K}\sum_{k=1}^{K}\frac{w(t_k)}{H_{\mathrm{exec}}d_{\mathrm{act}}}
 \sum_{h=1}^{H_{\mathrm{exec}}}\sum_{a=1}^{d_{\mathrm{act}}}
 \bigl[v^\pm(x_{ik},t_k;c)-u_{ik}\bigr]_{h,a}^{2}.
 \label{eq:deployed-errors}
\end{equation}
Thus, scoring excludes both the unexecuted action tail and padded output coordinates. At $t_k=0.5$, $w(t_k)=1$ and $x_{ik}=(\epsilon_k+A_i)/2$, recovering the fixed-time noise average. The noise-energy correction is candidate-independent and therefore cancels when ranking candidates. The two selection criteria maximize their respective deployed scores:
\begin{equation}
 \widehat R(A_i;c)=-E_i^+,\qquad
 \widehat S(A_i;c)=E_i^- - E_i^+.
 \label{eq:deployed-scores}
\end{equation}
The blocked scoring path reuses the original dense prefix cache while preventing action tokens from directly attending to visual keys. This induces an implicit negative distribution for scoring the same candidate, avoiding a second image prefill and explicit negative action generation.

For real-time deployment, we use a small number of fixed-time probes and restrict residual evaluation to the action coordinates executed before replanning (Eqs.~\eqref{eq:deployed-errors} and~\eqref{eq:deployed-scores}). This efficient design retains the key principles of likelihood-based candidate comparison while reducing inference cost.
We therefore treat the deployed scores as practical ranking heuristics motivated by the likelihood identities, and assess them empirically in Section \ref{sec:ablations} and Appendix \ref{app:ablations}.

\subsection{Baselines}
\label{app:sdn-taco}
PCD~\cite{wu2025pcd}, SDN~\cite{nguyen2026sdn}, and TACO~\cite{yang2025taco} are evaluated on frozen $\pi_0$ and $\pi_{0.5}$ policies. At each replanning step, the policy produces an action chunk $A_i=f_\theta(c;z_i)\in\mathbb R^{H\times d_{\mathrm{act}}}$ from context $c$ and initial noise $z_i$. The matrix representation is retained for action-space distances and coordinate-wise decoding.

\vspace{3pt}
\noindent\textbf{PCD~\cite{wu2025pcd}.}
Policy Contrastive Decoding contrasts action distributions conditioned on original and object-masked observations. The implementation follows the coordinate-wise KDE contrastive decoding logic. Task-relevant objects are localized with Grounding-DINO~\cite{liu2023groundingdino}, tracked with SAM2~\cite{ravi2024sam2}, and removed through LaMa inpainting. With $\widetilde c$ denoting the resulting image-masked context, the policy generates $N$ positive chunks $A_i=f_\theta(c;z_i)$ and $N$ negative chunks $\widetilde A_i=f_\theta(\widetilde c;\widetilde z_i)$ from independently sampled Gaussian noise pools.
For each time-action coordinate $r=(h,d)$, with $1\leq h\leq H$ and $1\leq d\leq d_{\mathrm{act}}$, Gaussian kernel density estimation (KDE) approximates the positive and negative marginal densities:
\begin{equation*}
 \widehat p_r^+(u)=\frac{1}{Nb_r^+}\sum_{j=1}^N\varphi\!\left(\frac{u-A_{j,r}}{b_r^+}\right),\qquad
 \widehat p_r^-(u)=\frac{1}{Nb_r^-}\sum_{j=1}^N\varphi\!\left(\frac{u-\widetilde A_{j,r}}{b_r^-}\right),
\end{equation*}
where $\varphi$ is the standard Gaussian density and $b_r^\pm=1.06\,s_r^\pm N^{-1/5}$, with $s_r^\pm$ the sample standard deviation of the corresponding pool. Each positive coordinate value receives a contrastive score
\begin{equation*}
 Q_{i,r}=\widehat p_r^+(A_{i,r})\left[\frac{\widehat p_r^+(A_{i,r})}{\widehat p_r^-(A_{i,r})}\right]^\alpha,\qquad
 i_r^*=\underset{i\in\mathcal I_r}{\arg\max}\ Q_{i,r},\quad A_r^*=A_{i_r^*,r},
\end{equation*}
where $\alpha=0.2$ and $\mathcal I_r=\{i:\widehat p_r^+(A_{i,r})\geq0.5\max_j\widehat p_r^+(A_{j,r})\}$. Gripper coordinates instead maximize the positive-only KDE over the positive pool. PCD requires two candidate-generation passes and external perception models.

\vspace{3pt}
\noindent\textbf{SDN~\cite{nguyen2026sdn}.}
SDN constructs masked camera images with task-specific object prompts, Grounding-DINO~\cite{liu2023groundingdino} detection at the first replanning step, and SAM2~\cite{ravi2024sam2} tracking thereafter, independently for external and wrist cameras. Pixels inside tracked bounding boxes are zeroed. Let $\widetilde c$ denote the context obtained by replacing the images in $c$ with these masked images. Shared initial noises produce positive and negative pools $\mathcal G=\{A_i\}_{i=1}^N$ and $\mathcal B=\{\widetilde A_i=f_\theta(\widetilde c;z_i)\}_{i=1}^N$. The grounding score is
\begin{equation*}
 G_i=\frac1k\sum_{j\in\mathcal N_{\mathcal B}(i)}\|A_i-\widetilde A_j\|_F
     -\frac1k\sum_{j\in\mathcal N_{\mathcal G}(i)}\|A_i-A_j\|_F.
\end{equation*}
The index sets $\mathcal N_{\mathcal G}(i)$ and $\mathcal N_{\mathcal B}(i)$ identify the $k$ nearest chunks to $A_i$ in the respective pools under the Frobenius norm; $\mathcal N_{\mathcal G}(i)$ excludes $i$. Among the $M_{\mathrm{SDN}}$ candidates with the largest grounding scores $G_i$, the candidate with the smallest discrete jerk is selected:
\begin{equation*}
 i^*=\underset{i\in\operatorname{Top}_{M_{\mathrm{SDN}}}(G)}{\arg\min}\ J(A_i), \quad J(A_i)=\left[\frac1{H-3}\sum_{h=1}^{H-3}\|\Delta^3a_{i,h}\|_2^2\right]^{1/2}.
\end{equation*}
Here $\Delta^3a_{i,h}=a_{i,h+3}-3a_{i,h+2}+3a_{i,h+1}-a_{i,h}$, $a_{i,h}\in\mathbb R^{d_{\mathrm{act}}}$ is step $h$ of chunk $A_i$, and $\operatorname{Top}_{M_{\mathrm{SDN}}}(G)$ returns the indices of the largest $M_{\mathrm{SDN}}$ grounding scores. SDN requires two candidate-generation passes and external perception models.

\vspace{3pt}
\noindent\textbf{TACO~\cite{yang2025taco}.}
TACO scores each candidate through a Coin-Flipping Network (CFN) using a feature $h_i\in\mathbb R^{1024}$ taken from the first action token immediately before the output projection in the final denoising forward pass. Training uses fifty demonstrations per task. For each training observation, fifty action candidates are generated, and the feature of the candidate with the smallest action error is retained. Demonstration targets are used only for this offline feature selection.
The CFN $F_\phi$ combines a trainable residual MLP with a frozen random prior. Let $\mathcal D_h$ be the retained feature dataset and $L=20$ the CFN output dimension. Each feature $h_j\in\mathcal D_h$ receives a fixed, independently sampled Rademacher vector $\xi_j\in\{-1,+1\}^L$:
\begin{align}
 \mathcal L_{\mathrm{CFN}}(\phi)&=\frac1{|\mathcal D_h|}\sum_{j=1}^{|\mathcal D_h|}\|F_\phi(h_j)-\xi_j\|_2^2,\\
 C_i&=\frac1{\max\{\|F_\phi(h_i)\|_2^2,10^{-12}\}}, \quad i^*=\argmax_{1\leq i\leq N} C_i.
\end{align}
Candidates are ranked by their pseudo-count scores $C_i$. The CFN uses hidden width 1536, three residual MLP blocks, and output dimension $L=20$. Separate CFNs are fitted for each task and policy, then reused across evaluation seeds and candidate counts. TACO does not require external perception models but does require task-specific evaluator training.

\section{Detailed Experimental Results}
\label{app:detailed-results}

\vspace{3pt}
\noindent\textbf{LIBERO-Long.}
Results are listed in Table~\ref{tab:23_New_combined_transposed}. All configurations follow Table~\ref{tab:overall-results}.
For $\pi_0$, likelihood scoring improves overall success from $87.07\%$ to $89.93\%$ at $N=8$ and $89.07\%$ at $N=16$, with notable gains on T7 (from $66.67\%$ to $85.33\%$) and T5 (from $72.67\%$ to $80.67\%$). For $\pi_{0.5}$, likelihood-ratio scoring raises overall success from $94.53\%$ to $96.60\%$ at both candidate budgets, improving T4, T9, and T10 by 7.34, 6.00, and 6.66 percentage points, respectively, at $N=16$.

\vspace{3pt}
\noindent\textbf{SimplerEnv-WidowX.}
As reported in Table~\ref{tab:simpler-widowx}, likelihood-ratio scoring with $N=16$ and $K=4$ outperforms single-sample execution on all four tasks, with the largest gain on Stack Cube (from $20.83\%$ to $40.28\%$). Increasing the probe budget from $K=1$ to $K=4$ further improves aggregate success from $52.78\%$ to $54.86\%$ at $N=8$ and from $53.12\%$ to $56.94\%$ at $N=16$.

\vspace{3pt}
\noindent\textbf{RoboTwin 2.0.}
As reported in Table~\ref{tab:transposed_tasks}, likelihood-ratio scoring with $N=16$ and $K=4$ achieves the highest overall mean success of $53.9\%$, outperforming single-sample execution ($48.5\%$), SDN ($51.5\%$), and TACO ($49.9\%$). Increasing $N$ from 8 to 16 improves the mean from $52.7\%$ to $53.9\%$, while increasing $K$ from 1 to 4 benefits only the $N=16$ setting ($53.4\%$ to $53.9\%$). Likelihood-ratio scoring consistently outperforms likelihood scoring at both candidate budgets, demonstrating the aggregate benefit of visual contrast.

\begin{table}[!htbp]
\caption{Task-level success rates (\%) on LIBERO-Long. Each cell shows the mean above and $\pm$ sample standard deviation below. \textcolor{bestmeanlightblue}{\textbf{Light blue bold}} marks the highest mean in each task column and the Overall column within each policy block. $N$ denotes the candidate count. Configurations match Table~\ref{tab:overall-results}. T1: Soup and sauce in basket;
T2: Cheese and butter in basket;
T3: Turn on stove and place moka;
T4: Black bowl in drawer;
T5: Mugs on plates;
T6: Book in caddy;
T7: Mug and pudding on plate;
T8: Soup and cheese in basket; 
T9: Moka pots on stove;
T10: Mug in microwave.}
\label{tab:23_New_combined_transposed}
\centering
\let\meanstd\topmeanstd
\footnotesize
\renewcommand{\arraystretch}{1.0}
\setlength{\tabcolsep}{1.5pt}
\begin{tabular*}{\textwidth}{@{}ll@{\extracolsep{\fill}}*{11}{c}@{}}
\toprule
\textbf{Algorithm} & $N$ & T1 & T2 & T3 & T4 & T5 & T6 & T7 & T8 & T9 & T10 & Overall \\
\midrule
\multicolumn{13}{l}{\textbf{Policy: $\pi_0$}} \\
Single sample & 1 &
\meanstd{\bestmean{98.00}}{3.46} & \meanstd{97.33}{1.15} & \meanstd{\bestmean{94.00}}{4.00} & \meanstd{86.67}{6.11} & \meanstd{72.67}{8.33} & \meanstd{\bestmean{98.00}}{2.00} & \meanstd{66.67}{12.22} & \meanstd{96.67}{3.06} & \meanstd{77.33}{11.72} & \meanstd{83.33}{8.08} & \meanstd{87.07}{0.81} \\
\addlinespace

PCD \cite{wu2025pcd} & 8
& \meanstd{91.33}{1.15} & \meanstd{98.00}{2.00} & \meanstd{93.33}{4.16} & \meanstd{92.00}{2.00} & \meanstd{70.00}{4.00} & \meanstd{87.33}{3.06} & \meanstd{73.33}{9.45} & \meanstd{95.33}{5.03} & \meanstd{62.67}{9.02} & \meanstd{\bestmean{93.33}}{1.15} & \meanstd{85.67}{2.05} \\
 & 16
& \meanstd{93.33}{2.31} & \meanstd{98.00}{2.00} & \meanstd{\bestmean{94.00}}{4.00} & \meanstd{92.67}{5.03} & \meanstd{72.67}{4.16} & \meanstd{88.67}{3.06} & \meanstd{78.00}{3.46} & \meanstd{96.67}{2.31} & \meanstd{56.67}{10.07} & \meanstd{91.33}{4.62} & \meanstd{86.20}{1.22} \\
\addlinespace

SDN \cite{nguyen2026sdn} & 8
& \meanstd{90.67}{7.02} & \meanstd{94.67}{2.31} & \meanstd{92.00}{0.00} & \meanstd{90.67}{5.03} & \meanstd{77.33}{3.06} & \meanstd{96.67}{1.15} & \meanstd{81.33}{5.03} & \meanstd{98.00}{2.00} & \meanstd{74.67}{7.57} & \meanstd{88.00}{5.29} & \meanstd{88.40}{0.72} \\
& 16
& \meanstd{90.67}{5.03} & \meanstd{97.33}{1.15} & \meanstd{92.67}{3.06} & \meanstd{91.33}{1.15} & \meanstd{74.67}{2.31} & \meanstd{94.00}{5.29} & \meanstd{80.67}{4.62} & \meanstd{96.00}{0.00} & \meanstd{74.67}{5.03} & \meanstd{88.67}{6.11} & \meanstd{88.07}{1.10} \\
\addlinespace

TACO \cite{yang2025taco} & 8
& \meanstd{93.33}{1.15} & \meanstd{\bestmean{99.33}}{1.15} & \meanstd{87.33}{11.72} & \meanstd{84.00}{10.58} & \meanstd{75.33}{1.15} & \meanstd{\bestmean{98.00}}{2.00} & \meanstd{83.33}{1.15} & \meanstd{97.33}{2.31} & \meanstd{76.67}{9.87} & \meanstd{88.00}{2.00} & \meanstd{88.27}{0.92} \\
& 16
& \meanstd{95.33}{1.15} & \meanstd{98.00}{3.46} & \meanstd{86.67}{9.45} & \meanstd{90.67}{4.16} & \meanstd{78.67}{3.06} & \meanstd{\bestmean{98.00}}{2.00} & \meanstd{82.00}{2.00} & \meanstd{96.67}{3.06} & \meanstd{74.67}{5.77} & \meanstd{86.00}{3.46} & \meanstd{88.67}{0.50} \\
\addlinespace

Likelihood Scoring & 8
& \meanstd{90.67}{2.31} & \meanstd{98.67}{1.15} & \meanstd{92.00}{4.00} & \meanstd{90.00}{3.46} & \meanstd{78.00}{13.86} & \meanstd{95.33}{1.15} & \meanstd{80.00}{0.00} & \meanstd{\bestmean{98.67}}{1.15} & \meanstd{\bestmean{84.67}}{3.06} & \meanstd{91.33}{5.03} & \meanstd{\bestmean{89.93}}{0.64} \\

 & 16
& \meanstd{90.00}{6.00} & \meanstd{96.00}{4.00} & \meanstd{89.33}{4.62} & \meanstd{88.00}{5.29} & \meanstd{\bestmean{80.67}}{4.16} & \meanstd{95.33}{1.15} & \meanstd{85.33}{1.15} & \meanstd{97.33}{2.31} & \meanstd{78.67}{3.06} & \meanstd{90.00}{6.00} & \meanstd{89.07}{0.61} \\
\addlinespace

Likelihood-Ratio Scoring & 8
& \meanstd{94.67}{5.03} & \meanstd{98.00}{0.00} & \meanstd{92.00}{5.29} & \meanstd{93.33}{1.15} & \meanstd{72.00}{10.39} & \meanstd{\bestmean{98.00}}{0.00} & \meanstd{\bestmean{86.67}}{9.45} & \meanstd{94.67}{4.16} & \meanstd{74.67}{16.29} & \meanstd{76.00}{4.00} & \meanstd{88.00}{2.55} \\

 & 16
& \meanstd{91.33}{8.33} & \meanstd{96.67}{3.06} & \meanstd{84.00}{9.17} & \meanstd{\bestmean{94.00}}{5.29} & \meanstd{74.67}{1.15} & \meanstd{96.00}{3.46} & \meanstd{80.67}{2.31} & \meanstd{95.33}{1.15} & \meanstd{73.33}{4.16} & \meanstd{80.00}{7.21} & \meanstd{86.60}{1.25} \\
\midrule
\multicolumn{13}{l}{\textbf{Policy: $\pi_{0.5}$}} \\
Single sample & 1 &
\meanstd{\bestmean{98.67}}{1.15} & \meanstd{98.67}{1.15} & \meanstd{99.33}{1.15} & \meanstd{87.33}{4.16} & \meanstd{98.00}{2.00} & \meanstd{98.67}{2.31} & \meanstd{94.67}{4.16} & \meanstd{99.33}{1.15} & \meanstd{80.00}{5.29} & \meanstd{90.67}{4.16} & \meanstd{94.53}{0.31} \\
\addlinespace

PCD \cite{wu2025pcd} & 8
& \meanstd{98.00}{2.00} & \meanstd{97.33}{1.15} & \meanstd{\bestmean{100.00}}{0.00} & \meanstd{94.00}{5.29} & \meanstd{97.33}{1.15} & \meanstd{\bestmean{100.00}}{0.00} & \meanstd{96.00}{2.00} & \meanstd{\bestmean{100.00}}{0.00} & \meanstd{82.00}{7.21} & \meanstd{92.00}{5.29} & \meanstd{95.67}{1.81} \\
 & 16
& \meanstd{96.67}{2.31} & \meanstd{97.33}{3.06} & \meanstd{\bestmean{100.00}}{0.00} & \meanstd{\bestmean{94.67}}{2.31} & \meanstd{96.67}{1.15} & \meanstd{\bestmean{100.00}}{0.00} & \meanstd{97.33}{3.06} & \meanstd{98.67}{1.15} & \meanstd{81.33}{4.16} & \meanstd{92.67}{3.06} & \meanstd{95.53}{0.90} \\
\addlinespace

SDN \cite{nguyen2026sdn} & 8
& \meanstd{96.00}{0.00} & \meanstd{96.67}{3.06} & \meanstd{99.33}{1.15} & \meanstd{\bestmean{94.67}}{2.31} & \meanstd{96.67}{4.16} & \meanstd{99.33}{1.15} & \meanstd{96.67}{1.15} & \meanstd{\bestmean{100.00}}{0.00} & \meanstd{80.67}{5.03} & \meanstd{94.00}{2.00} & \meanstd{95.40}{0.20} \\
& 16
& \meanstd{98.00}{0.00} & \meanstd{96.67}{1.15} & \meanstd{\bestmean{100.00}}{0.00} & \meanstd{90.67}{5.03} & \meanstd{98.00}{2.00} & \meanstd{99.33}{1.15} & \meanstd{\bestmean{98.67}}{2.31} & \meanstd{99.33}{1.15} & \meanstd{84.67}{5.03} & \meanstd{95.33}{2.31} & \meanstd{96.07}{0.42} \\
\addlinespace

TACO \cite{yang2025taco} & 8
& \meanstd{98.00}{2.00} & \meanstd{96.67}{1.15} & \meanstd{\bestmean{100.00}}{0.00} & \meanstd{\bestmean{94.67}}{1.15} & \meanstd{94.00}{4.00} & \meanstd{\bestmean{100.00}}{0.00} & \meanstd{96.67}{1.15} & \meanstd{99.33}{1.15} & \meanstd{\bestmean{87.33}}{3.06} & \meanstd{\bestmean{97.33}}{2.31} & \meanstd{96.40}{0.53} \\
& 16
& \meanstd{96.67}{3.06} & \meanstd{98.67}{2.31} & \meanstd{\bestmean{100.00}}{0.00} & \meanstd{92.67}{3.06} & \meanstd{96.00}{2.00} & \meanstd{\bestmean{100.00}}{0.00} & \meanstd{98.00}{0.00} & \meanstd{99.33}{1.15} & \meanstd{86.00}{2.00} & \meanstd{94.00}{2.00} & \meanstd{96.13}{0.81} \\
\addlinespace

Likelihood Scoring & 8
& \meanstd{96.67}{2.31} & \meanstd{97.33}{1.15} & \meanstd{99.33}{1.15} & \meanstd{91.33}{3.06} & \meanstd{98.00}{2.00} & \meanstd{99.33}{1.15} & \meanstd{98.00}{2.00} & \meanstd{\bestmean{100.00}}{0.00} & \meanstd{86.00}{2.00} & \meanstd{95.33}{2.31} & \meanstd{96.13}{0.42} \\

 & 16
& \meanstd{98.00}{0.00} & \meanstd{98.00}{3.46} & \meanstd{99.33}{1.15} & \meanstd{92.00}{2.00} & \meanstd{\bestmean{98.67}}{1.15} & \meanstd{\bestmean{100.00}}{0.00} & \meanstd{95.33}{3.06} & \meanstd{98.67}{1.15} & \meanstd{84.67}{4.62} & \meanstd{94.00}{2.00} & \meanstd{95.87}{0.99} \\
\addlinespace

Likelihood-Ratio Scoring & 8
& \meanstd{\bestmean{98.67}}{1.15} & \meanstd{\bestmean{100.00}}{0.00} & \meanstd{\bestmean{100.00}}{0.00} & \meanstd{\bestmean{94.67}}{2.31} & \meanstd{96.00}{2.00} & \meanstd{99.33}{1.15} & \meanstd{\bestmean{98.67}}{1.15} & \meanstd{99.33}{1.15} & \meanstd{86.00}{3.46} & \meanstd{93.33}{1.15} & \meanstd{\bestmean{96.60}}{0.72} \\
 & 16
& \meanstd{97.33}{3.06} & \meanstd{\bestmean{100.00}}{0.00} & \meanstd{\bestmean{100.00}}{0.00} & \meanstd{\bestmean{94.67}}{1.15} & \meanstd{96.00}{4.00} & \meanstd{\bestmean{100.00}}{0.00} & \meanstd{96.00}{0.00} & \meanstd{98.67}{2.31} & \meanstd{86.00}{4.00} & \meanstd{\bestmean{97.33}}{3.06} & \meanstd{\bestmean{96.60}}{0.69} \\
\bottomrule
\end{tabular*}
\end{table}

\begin{table}[!htbp]
\caption{Task-level success rates (\%) on SimplerEnv-WidowX with $\pi_0$. Each cell shows the mean above and $\pm$ sample standard deviation below. \textcolor{bestmeanlightblue}{\textbf{Light blue bold}} marks the highest mean in each row.}
\label{tab:simpler-widowx}
\centering
\let\meanstd\topmeanstd
\scriptsize
\setlength{\tabcolsep}{2pt}
\begin{tabular*}{\linewidth}{@{\extracolsep{\fill}}p{2cm}*{15}{c}@{}}
\toprule
\multirow{3}{*}{Task}
& \multirow{3}{*}{\(\pi_{0}\)}
& \multicolumn{2}{c}{\(\pi_{0}\)+PCD \cite{wu2025pcd}}
& \multicolumn{2}{c}{\(\pi_{0}\)+SDN \cite{nguyen2026sdn}}
& \multicolumn{2}{c}{\(\pi_{0}\)+TACO \cite{yang2025taco}}
& \multicolumn{4}{c}{\(\pi_{0}\)+Likelihood Scoring}
& \multicolumn{4}{c}{\(\pi_{0}\)+Likelihood-Ratio Scoring} \\
\cmidrule(lr){3-4}
\cmidrule(lr){5-6}
\cmidrule(lr){7-8}
\cmidrule(lr){9-12}
\cmidrule(lr){13-16}
& & \multirow{2}{*}{N8} & \multirow{2}{*}{N16}
& \multirow{2}{*}{N8} & \multirow{2}{*}{N16}
& \multirow{2}{*}{N8} & \multirow{2}{*}{N16}
& \multicolumn{2}{c}{N8} & \multicolumn{2}{c}{N16}
& \multicolumn{2}{c}{N8} & \multicolumn{2}{c}{N16} \\
\cmidrule(lr){9-10}
\cmidrule(lr){11-12}
\cmidrule(lr){13-14}
\cmidrule(lr){15-16}
& & & & & & & & K1 & K4 & K1 & K4 &
\makebox[3.5em][c]{K1} & \makebox[3.5em][c]{K4} &
\makebox[3.5em][c]{K1} & \makebox[3.5em][c]{K4} \\
\midrule
Spoon Towel
& \meanstd{$45.83$}{0.00}
& \meanstd{$48.61$}{6.36} & \meanstd{$40.28$}{6.36}
& \meanstd{$43.06$}{8.67} & \meanstd{$54.17$}{4.17}
& \meanstd{$45.83$}{4.17} & \meanstd{$54.17$}{4.17}
& \meanstd{$47.22$}{6.36} & \meanstd{$45.83$}{7.22}
& \meanstd{$45.83$}{11.02} & \meanstd{$54.17$}{8.33}
& \meanstd{$54.17$}{8.33} & \meanstd{$54.17$}{4.17}
& \meanstd{$50.00$}{4.17} & \meanstd{$\textcolor{bestmeanlightblue}{\mathbf{55.56}}$}{2.41} \\
Carrot Plate
& \meanstd{$29.17$}{4.17}
& \meanstd{$30.56$}{10.49} & \meanstd{$29.17$}{12.50}
& \meanstd{$31.94$}{6.36} & \meanstd{$26.39$}{6.36}
& \meanstd{$\textcolor{bestmeanlightblue}{\mathbf{45.83}}$}{4.17} & \meanstd{$41.67$}{8.33}
& \meanstd{$43.06$}{6.36} & \meanstd{$33.33$}{4.17}
& \meanstd{$40.28$}{6.36} & \meanstd{$40.28$}{12.03}
& \meanstd{$31.94$}{2.41} & \meanstd{$37.50$}{15.02}
& \meanstd{$34.72$}{8.67} & \meanstd{$36.11$}{4.81} \\
Stack Cube
& \meanstd{$20.83$}{4.17}
& \meanstd{$30.56$}{2.41} & \meanstd{$29.17$}{8.33}
& \meanstd{$27.78$}{2.41} & \meanstd{$38.89$}{6.36}
& \meanstd{$29.17$}{8.33} & \meanstd{$31.94$}{14.63}
& \meanstd{$29.17$}{4.17} & \meanstd{$23.61$}{4.81}
& \meanstd{$19.44$}{6.36} & \meanstd{$29.17$}{4.17}
& \meanstd{$36.11$}{9.62} & \meanstd{$31.94$}{6.36}
& \meanstd{$33.33$}{8.33} & \meanstd{$\textcolor{bestmeanlightblue}{\mathbf{40.28}}$}{2.41} \\
Eggplant Basket
& \meanstd{$84.72$}{6.36}
& \meanstd{$84.72$}{6.36} & \meanstd{$86.11$}{6.36}
& \meanstd{$90.28$}{6.36} & \meanstd{$76.39$}{6.36}
& \meanstd{$84.72$}{8.67} & \meanstd{$86.11$}{4.81}
& \meanstd{$87.50$}{8.33} & \meanstd{$93.06$}{2.41}
& \meanstd{$90.28$}{4.81} & \meanstd{$88.89$}{2.41}
& \meanstd{$88.89$}{6.36} & \meanstd{$\textcolor{bestmeanlightblue}{\mathbf{95.83}}$}{0.00}
& \meanstd{$94.44$}{6.36} & \meanstd{$\textcolor{bestmeanlightblue}{\mathbf{95.83}}$}{0.00} \\
\midrule
\textbf{Overall}
& \meanstd{$45.14$}{2.17}
& \meanstd{$48.61$}{1.20} & \meanstd{$46.18$}{5.74}
& \meanstd{$48.26$}{2.17} & \meanstd{$48.96$}{3.76}
& \meanstd{$51.39$}{0.60} & \meanstd{$53.47$}{1.59}
& \meanstd{$51.74$}{1.59} & \meanstd{$48.96$}{1.04}
& \meanstd{$48.96$}{3.61} & \meanstd{$53.12$}{3.76}
& \meanstd{$52.78$}{2.41} & \meanstd{$54.86$}{4.70}
& \meanstd{$53.12$}{4.54} & \meanstd{$\textcolor{bestmeanlightblue}{\mathbf{56.94}}$}{1.59} \\
\bottomrule
\end{tabular*}
\end{table}

\begin{table}[!htbp]
\caption{Task-level success rates (\%) on RoboTwin 2.0 tasks with $\pi_{0.5}$. Each cell shows the mean above and $\pm$ sample standard deviation below. \textcolor{bestmeanlightblue}{\textbf{Light blue bold}} marks the highest mean in each row. Overall (all ten) averages success rates equally across all ten tasks within each bank, then reports the mean and sample standard deviation across the four bank averages.}
\label{tab:transposed_tasks}
\centering
\let\meanstd\topmeanstd
\scriptsize
\setlength{\tabcolsep}{2pt}
\begin{tabular*}{\linewidth}{@{\extracolsep{\fill}}p{2.2cm}*{15}{c}@{}}
\toprule
\multirow{3}{*}{Task}
& \multirow{3}{*}{\(\pi_{0.5}\)}
& \multicolumn{2}{c}{\(\pi_{0.5}\)+PCD \cite{wu2025pcd}}
& \multicolumn{2}{c}{\(\pi_{0.5}\)+SDN \cite{nguyen2026sdn}}
& \multicolumn{2}{c}{\(\pi_{0.5}\)+TACO \cite{yang2025taco}}
& \multicolumn{4}{c}{\(\pi_{0.5}\)+Likelihood Scoring}
& \multicolumn{4}{c}{\(\pi_{0.5}\)+Likelihood-Ratio Scoring} \\
\cmidrule(lr){3-4}\cmidrule(lr){5-6}\cmidrule(lr){7-8}\cmidrule(lr){9-12}\cmidrule(lr){13-16}
& & \multirow{2}{*}{N8} & \multirow{2}{*}{N16}
& \multirow{2}{*}{N8} & \multirow{2}{*}{N16}
& \multirow{2}{*}{N8} & \multirow{2}{*}{N16}
& \multicolumn{2}{c}{N8} & \multicolumn{2}{c}{N16}
& \multicolumn{2}{c}{N8} & \multicolumn{2}{c}{N16} \\
\cmidrule(lr){9-10}\cmidrule(lr){11-12}\cmidrule(lr){13-14}\cmidrule(lr){15-16}
& & & & & & & & K1 & K4 & K1 & K4 &
\makebox[3.5em]{K1} & \makebox[3.5em]{K4} &
\makebox[3.5em]{K1} & \makebox[3.5em]{K4} \\
\midrule
Handover Block
& \meanstd{$35.0$}{6.22}
& \meanstd{$40.5$}{5.26} & \meanstd{$35.5$}{4.43}
& \meanstd{$27.0$}{7.57}
& \meanstd{$30.5$}{5.00}
& \meanstd{$29.0$}{7.39}
& \meanstd{$30.5$}{5.74}
& \meanstd{$33.5$}{9.00}
& \meanstd{$34.5$}{9.98}
& \meanstd{$34.5$}{5.26}
& \meanstd{$35.0$}{5.03}
& \meanstd{$38.5$}{4.43}
& \meanstd{$39.0$}{5.77}
& \meanstd{$41.5$}{5.00}
& \meanstd{$\textcolor{bestmeanlightblue}{\mathbf{45.5}}$}{8.85} \\
Hanging Mug
& \meanstd{$30.5$}{3.79}
& \meanstd{$28.5$}{5.74} & \meanstd{$34.5$}{3.00}
& \meanstd{$28.5$}{3.79}
& \meanstd{$32.0$}{8.79}
& \meanstd{$31.5$}{4.12}
& \meanstd{$28.0$}{9.52}
& \meanstd{$29.0$}{4.76}
& \meanstd{$30.5$}{3.42}
& \meanstd{$34.0$}{7.12}
& \meanstd{$31.5$}{5.97}
& \meanstd{$33.0$}{2.58}
& \meanstd{$33.0$}{2.58}
& \meanstd{$\textcolor{bestmeanlightblue}{\mathbf{35.5}}$}{4.73}
& \meanstd{$33.5$}{4.43} \\
Put Cabinet
& \meanstd{$41.0$}{4.76}
& \meanstd{$36.0$}{5.66} & \meanstd{$39.0$}{2.58}
& \meanstd{$39.5$}{4.43}
& \meanstd{$44.5$}{1.91}
& \meanstd{$42.0$}{2.83}
& \meanstd{$38.5$}{2.52}
& \meanstd{$39.5$}{3.42}
& \meanstd{$34.5$}{2.52}
& \meanstd{$37.0$}{6.22}
& \meanstd{$33.0$}{5.29}
& \meanstd{$43.5$}{5.26}
& \meanstd{$\textcolor{bestmeanlightblue}{\mathbf{46.0}}$}{4.32}
& \meanstd{$42.0$}{2.31}
& \meanstd{$41.5$}{4.12} \\
Scan Object
& \meanstd{$29.5$}{3.00}
& \meanstd{$33.0$}{3.83} & \meanstd{$36.0$}{4.32}
& \meanstd{$35.0$}{8.41}
& \meanstd{$37.0$}{4.76}
& \meanstd{$39.0$}{1.15}
& \meanstd{$33.5$}{5.00}
& \meanstd{$33.0$}{6.63}
& \meanstd{$31.0$}{6.63}
& \meanstd{$39.5$}{4.43}
& \meanstd{$29.0$}{2.58}
& \meanstd{$37.5$}{5.26}
& \meanstd{$37.5$}{5.00}
& \meanstd{$\textcolor{bestmeanlightblue}{\mathbf{40.5}}$}{3.42}
& \meanstd{$37.5$}{4.73} \\
Stack Blocks Three
& \meanstd{$53.5$}{4.12}
& \meanstd{$54.0$}{3.65} & \meanstd{$56.0$}{4.32}
& \meanstd{$56.0$}{4.90}
& \meanstd{$64.0$}{6.73}
& \meanstd{$66.5$}{8.54}
& \meanstd{$65.5$}{9.15}
& \meanstd{$59.0$}{5.03}
& \meanstd{$64.0$}{7.12}
& \meanstd{$59.5$}{2.52}
& \meanstd{$64.0$}{5.89}
& \meanstd{$61.5$}{4.43}
& \meanstd{$\textcolor{bestmeanlightblue}{\mathbf{67.0}}$}{2.58}
& \meanstd{$62.0$}{2.83}
& \meanstd{$60.5$}{2.52} \\
Place Bread Skillet
& \meanstd{$62.2$}{4.25}
& \meanstd{$59.7$}{2.57} & \meanstd{$54.1$}{6.77}
& \meanstd{$65.3$}{5.53}
& \meanstd{$65.8$}{7.14}
& \meanstd{$61.2$}{3.73}
& \meanstd{$61.7$}{4.53}
& \meanstd{$65.8$}{4.53}
& \meanstd{$67.3$}{5.77}
& \meanstd{$65.8$}{4.53}
& \meanstd{$\textcolor{bestmeanlightblue}{\mathbf{67.9}}$}{4.82}
& \meanstd{$66.3$}{5.40}
& \meanstd{$62.2$}{6.12}
& \meanstd{$61.2$}{11.18}
& \meanstd{$64.8$}{3.49} \\
Place Fan
& \meanstd{$69.5$}{5.00}
& \meanstd{$68.0$}{3.65} & \meanstd{$68.5$}{3.42}
& \meanstd{$\textcolor{bestmeanlightblue}{\mathbf{75.5}}$}{1.91}
& \meanstd{$68.5$}{4.12}
& \meanstd{$71.5$}{1.91}
& \meanstd{$72.5$}{5.26}
& \meanstd{$69.5$}{2.52}
& \meanstd{$72.0$}{4.00}
& \meanstd{$71.5$}{7.55}
& \meanstd{$74.5$}{5.00}
& \meanstd{$68.0$}{4.00}
& \meanstd{$66.0$}{7.83}
& \meanstd{$72.5$}{5.74}
& \meanstd{$74.0$}{3.27} \\
Click Bell
& \meanstd{$64.0$}{2.83}
& \meanstd{$69.5$}{3.00} & \meanstd{$71.5$}{1.91}
& \meanstd{$67.5$}{4.73}
& \meanstd{$69.0$}{2.00}
& \meanstd{$66.0$}{2.83}
& \meanstd{$65.5$}{6.81}
& \meanstd{$67.0$}{3.46}
& \meanstd{$67.5$}{3.00}
& \meanstd{$63.0$}{2.58}
& \meanstd{$65.0$}{4.76}
& \meanstd{$\textcolor{bestmeanlightblue}{\mathbf{77.5}}$}{4.12}
& \meanstd{$72.5$}{1.91}
& \meanstd{$76.5$}{4.12}
& \meanstd{$74.5$}{5.74} \\
Turn Switch
& \meanstd{$53.5$}{1.00}
& \meanstd{$54.0$}{1.63} & \meanstd{$55.0$}{2.00}
& \meanstd{$55.5$}{3.00}
& \meanstd{$56.5$}{4.12}
& \meanstd{$54.0$}{3.65}
& \meanstd{$55.0$}{1.15}
& \meanstd{$54.0$}{4.32}
& \meanstd{$55.0$}{2.58}
& \meanstd{$53.0$}{3.83}
& \meanstd{$54.5$}{3.42}
& \meanstd{$55.5$}{3.00}
& \meanstd{$54.0$}{2.31}
& \meanstd{$50.0$}{1.63}
& \meanstd{$\textcolor{bestmeanlightblue}{\mathbf{57.0}}$}{2.58} \\
Lift Pot
& \meanstd{$46.5$}{2.52}
& \meanstd{$47.5$}{1.91} & \meanstd{$43.0$}{2.58}
& \meanstd{$46.5$}{3.00}
& \meanstd{$47.0$}{2.00}
& \meanstd{$48.0$}{2.83}
& \meanstd{$48.5$}{1.91}
& \meanstd{$48.5$}{1.91}
& \meanstd{$48.5$}{3.42}
& \meanstd{$48.5$}{1.91}
& \meanstd{$49.0$}{2.58}
& \meanstd{$48.0$}{4.32}
& \meanstd{$50.0$}{2.83}
& \meanstd{$\textcolor{bestmeanlightblue}{\mathbf{52.0}}$}{1.63}
& \meanstd{$50.0$}{1.63} \\
\midrule
\textbf{Overall (all ten)}
& \meanstd{$48.5$}{0.81}
& \meanstd{$49.1$}{0.93} & \meanstd{$49.3$}{0.83}
& \meanstd{$49.6$}{1.51}
& \meanstd{$51.5$}{1.86}
& \meanstd{$50.9$}{1.50}
& \meanstd{$49.9$}{1.39}
& \meanstd{$49.9$}{2.38}
& \meanstd{$50.5$}{2.11}
& \meanstd{$50.6$}{1.55}
& \meanstd{$50.3$}{0.63}
& \meanstd{$52.9$}{2.05}
& \meanstd{$52.7$}{1.70}
& \meanstd{$53.4$}{1.90}
& \meanstd{$\textcolor{bestmeanlightblue}{\mathbf{53.9}}$}{1.42} \\
\bottomrule
\end{tabular*}
\end{table}

\begin{figure*}[htbp!]
\centering
\includegraphics[width=1.0\linewidth,keepaspectratio]{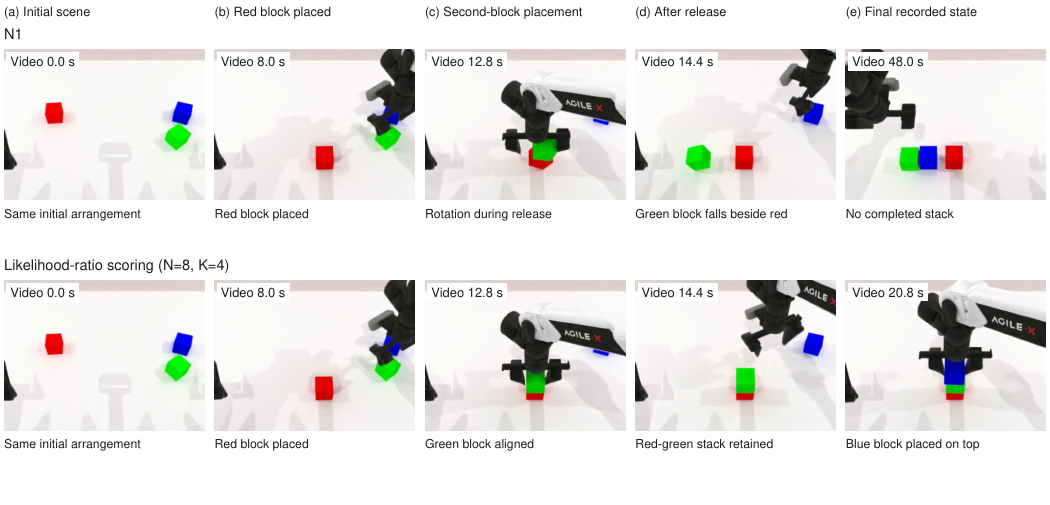}
\caption{\textbf{Precise placement in a paired Stack Blocks Three example.} Single-sample execution (top) and likelihood-ratio scoring with $N=8$, $K=4$ (bottom) start from the same recorded initial state. (a) Initial scene. (b) Both rollouts position the red base block. (c) The green block rotates during release in the single-sample rollout. (d) It falls beside the red block, whereas scoring retains the red-green stack. (e) The single-sample rollout does not recover a stack. The scoring rollout places the blue block on top.}
\label{fig:stack-blocks-three-case}
\end{figure*}

\vspace{3pt}
\noindent\textbf{Case study: precise alignment in Stack Blocks Three.}
Stack Blocks Three requires building a stable tower by placing the red block as the base, followed by the green and blue blocks. Figure~\ref{fig:stack-blocks-three-case} compares single-sample execution with likelihood-ratio scoring ($N=8$, $K=4$) from identical initial states. Both rollouts successfully place the red block. During the second placement, however, the single-sample rollout rotates the green block upon release, causing it to fall beside the red block. Although the policy subsequently attempts to place the blue block, it fails to recover the tower by the final recorded frame. In contrast, likelihood-ratio scoring selects an action chunk that keeps the green block aligned on the red block after release, allowing the policy to place the blue block on top and complete the tower.
This example illustrates how candidate selection using the frozen policy can improve precision during critical placement stages. Consistent with this observation, Table~\ref{tab:transposed_tasks} reports gains from both scoring methods, with likelihood-ratio scoring achieving the highest observed mean success on this task. The qualitative results further illustrate the potential benefit of incorporating direct visual support into action selection.

\section{Additional Ablations}
\label{app:ablations}

\begin{table}[!t]
\caption{\textbf{Negative-only scoring ablation on SimplerEnv-WidowX.} Task success rates (\%) for the frozen $\pi_0$ policy with four Gaussian probes at $t=0.5$. Results are reported as mean $\pm$ sample standard deviation across three evaluation noise groups. Overall is the four-task average computed within each group. \textcolor{bestmeanlightblue}{\textbf{Light blue bold}} marks the highest mean in each column within each candidate budget.}
\label{tab:simpler-negative-only}
\centering
\small
\setlength{\tabcolsep}{4pt}
\begin{tabular*}{\linewidth}{@{\extracolsep{\fill}}clccccc@{}}
\toprule
$N$ & Scoring Criterion & \makecell{Spoon\\Towel} & \makecell{Carrot\\Plate} & \makecell{Stack\\Cube} & \makecell{Eggplant\\Basket} & Overall \\
\midrule
8 & Positive only ($-E_i^+$) & $45.83\,\stddev{7.22}$ & $33.33\,\stddev{4.17}$ & $23.61\,\stddev{4.81}$ & $93.06\,\stddev{2.41}$ & $48.96\,\stddev{1.04}$ \\
8 & Negative only ($E_i^-$) & $45.83\,\stddev{0.00}$ & $26.39\,\stddev{8.67}$ & $30.56\,\stddev{10.49}$ & $93.06\,\stddev{6.36}$ & $48.96\,\stddev{5.80}$ \\
8 & \makecell[l]{Likelihood-Ratio Scoring\\($E_i^- - E_i^+$)} & $\textcolor{bestmeanlightblue}{\mathbf{54.17}}\,\stddev{4.17}$ & $\textcolor{bestmeanlightblue}{\mathbf{37.50}}\,\stddev{15.02}$ & $\textcolor{bestmeanlightblue}{\mathbf{31.94}}\,\stddev{6.36}$ & $\textcolor{bestmeanlightblue}{\mathbf{95.83}}\,\stddev{0.00}$ & $\textcolor{bestmeanlightblue}{\mathbf{54.86}}\,\stddev{4.70}$ \\
\midrule
16 & Positive only ($-E_i^+$) & $54.17\,\stddev{8.33}$ & $\textcolor{bestmeanlightblue}{\mathbf{40.28}}\,\stddev{12.03}$ & $29.17\,\stddev{4.17}$ & $88.89\,\stddev{2.41}$ & $53.12\,\stddev{3.76}$ \\
16 & Negative only ($E_i^-$) & $50.00\,\stddev{8.33}$ & $25.00\,\stddev{11.02}$ & $36.11\,\stddev{4.81}$ & $\textcolor{bestmeanlightblue}{\mathbf{97.22}}\,\stddev{4.81}$ & $52.08\,\stddev{2.76}$ \\
16 & \makecell[l]{Likelihood-Ratio Scoring\\($E_i^- - E_i^+$)} & $\textcolor{bestmeanlightblue}{\mathbf{55.56}}\,\stddev{2.41}$ & $36.11\,\stddev{4.81}$ & $\textcolor{bestmeanlightblue}{\mathbf{40.28}}\,\stddev{2.41}$ & $95.83\,\stddev{0.00}$ & $\textcolor{bestmeanlightblue}{\mathbf{56.94}}\,\stddev{1.59}$ \\
\bottomrule
\end{tabular*}
\end{table}

\vspace{3pt}
\noindent\textbf{Is the negative distribution alone sufficient for candidate selection?}
To isolate the negative distribution's contribution, we evaluate a negative-only selector on four SimplerEnv-WidowX tasks. It maximizes $E_i^-$, while likelihood and likelihood-ratio scoring maximize $-E_i^+$ and $E_i^- - E_i^+$, respectively (Eq.~\eqref{eq:deployed-errors}). All configurations follow the previous experiments.
Table~\ref{tab:simpler-negative-only} shows that likelihood-ratio scoring achieves the highest overall success at both budgets: $54.86\%$ for $N=8$ and $56.94\%$ for $N=16$. Negative-only scoring matches positive-only scoring at $N=8$ and underperforms it at $N=16$. These results indicate that the negative term alone is insufficient and that combining both terms improves overall action selection.

\vspace{3pt}
\noindent\textbf{Which modality should be blocked?}
Table~\ref{tab:ablation-mask-modality} compares blocking different modalities when constructing the negative distribution. Vision blocking consistently achieves the highest success rate across both policies and candidate budgets, reaching $88.00\%$ and $86.60\%$ for $\pi_0$, and $96.60\%$ for $\pi_{0.5}$. These results suggest that blocking visual information provides the most effective negative distribution for likelihood-ratio scoring.

\begin{table}[!t]
\caption{\textbf{Modality-blocking ablation on LIBERO-Long.} Success rates (\%) are reported as mean $\pm$ sample standard deviation across three evaluation noise groups. Columns indicate the blocked modality for likelihood-ratio scoring. All configurations follow Table~\ref{tab:overall-results}. \textcolor{bestmeanlightblue}{\textbf{Light blue bold}} marks the highest mean within each policy and candidate budget.}
\label{tab:ablation-mask-modality}
\centering
\small
\setlength{\tabcolsep}{8pt}
\begin{tabular*}{\linewidth}{@{\extracolsep{\fill}}c ccc ccc@{}}
\toprule
 & \multicolumn{3}{c}{$\pi_0$} & \multicolumn{3}{c}{$\pi_{0.5}$} \\
\cmidrule(lr){2-4}\cmidrule(lr){5-7}
$N$ & Vision & Instruction & State & Vision & Instruction & State \\
\midrule
8 & $\textcolor{bestmeanlightblue}{\mathbf{88.00}}\,\stddev{2.55}$ & $87.27\,\stddev{1.55}$ & $82.00\,\stddev{0.72}$ & $\textcolor{bestmeanlightblue}{\mathbf{96.60}}\,\stddev{0.72}$ & $95.20\,\stddev{0.60}$ & $95.53\,\stddev{1.01}$ \\
16 & $\textcolor{bestmeanlightblue}{\mathbf{86.60}}\,\stddev{1.25}$ & $84.47\,\stddev{1.03}$ & $81.73\,\stddev{1.21}$ & $\textcolor{bestmeanlightblue}{\mathbf{96.60}}\,\stddev{0.69}$ & $95.60\,\stddev{0.20}$ & $95.53\,\stddev{1.21}$ \\
\bottomrule
\end{tabular*}
\end{table}

\vspace{3pt}
\noindent\textbf{Does time weighting improve multi-time scoring?}
We compare multi-time scoring with $w(t)=t/(1-t)$ against an unweighted variant with $w(t)=1$, for both likelihood and likelihood-ratio scoring. Table~\ref{tab:ablation-time-weighting} evaluates the frozen $\pi_{0.5}$ policy on LIBERO-Long with $N\in\{8,16\}$ and $K=4$, using two independent Gaussian probes at each of $t\in\{0.2,0.8\}$.
Weighted scoring achieves higher mean success in three of the four comparisons. The exception is likelihood scoring at $N=16$, where the weighted and unweighted variants perform similarly, with the weighted variant slightly lower ($95.87\%$ versus $96.07\%$). The gains are most pronounced for likelihood-ratio scoring, which improves by $1.33$ and $1.27$ percentage points at $N=8$ and $N=16$, respectively. These results support the benefit of time weighting, particularly for likelihood-ratio scoring.
\begin{table}[!t]
\caption{\textbf{Time-weighting ablation on LIBERO-Long.} Success rates (\%) for frozen $\pi_{0.5}$ with $K=4$: two independent Gaussian probes at each of $t=0.2$ and $0.8$. Values are mean $\pm$ sample standard deviation across three evaluation noise groups. \textcolor{bestmeanlightblue}{\textbf{Light blue bold}} marks the higher mean in each row.}
\label{tab:ablation-time-weighting}
\centering
\small
\setlength{\tabcolsep}{8pt}
\begin{tabular*}{\linewidth}{@{\extracolsep{\fill}}lccc@{}}
\toprule
Scoring criterion & $N$ & Weighted: $w(t)=\frac{t}{1-t}$ & Unweighted: $w(t)=1$ \\
\midrule
Likelihood & 8 & $\textcolor{bestmeanlightblue}{\mathbf{96.13}}\,\stddev{0.42}$ & $95.80\,\stddev{0.35}$ \\
Likelihood & 16 & $95.87\,\stddev{0.99}$ & $\textcolor{bestmeanlightblue}{\mathbf{96.07}}\,\stddev{0.83}$ \\
\midrule
Likelihood-Ratio & 8 & $\textcolor{bestmeanlightblue}{\mathbf{96.60}}\,\stddev{0.72}$ & $95.27\,\stddev{0.92}$ \\
Likelihood-Ratio & 16 & $\textcolor{bestmeanlightblue}{\mathbf{96.60}}\,\stddev{0.69}$ & $95.33\,\stddev{0.50}$ \\
\bottomrule
\end{tabular*}
\end{table}

\vspace{3pt}
\noindent\textbf{Can visual support improve performance in OOD environments?}
Likelihood-ratio scoring favors actions better supported by the full condition, motivating its use on visually demanding tasks.
We evaluate likelihood-guided sampling across ten RoboTwin tasks under background distribution shifts introduced by RoboTwin's background randomization feature, while the policy is trained with a single background. Table~\ref{tab:background} compares the $N=1$ baseline with likelihood and likelihood-ratio scoring. Likelihood-ratio scoring improves task success from $39.17\%$ to $41.07\%$. These results suggest that accounting for visual support can improve action selection under background distribution shifts.
\begin{table}[!htbp]
\caption{\textbf{Background OOD evaluation on RoboTwin.} Task success rates (\%) are mean $\pm$ sample standard deviation across four noise groups. PCD, SDN, TACO, likelihood, and likelihood-ratio scoring use $N=16$; the two likelihood-based selectors use $K=4$.}
\label{tab:background}
\centering
\small
\setlength{\tabcolsep}{4pt}
\begin{tabular*}{\linewidth}{@{\extracolsep{\fill}}lcccccc@{}}
\toprule
Task & $N=1$ & PCD~\cite{wu2025pcd} & SDN~\cite{nguyen2026sdn} & TACO~\cite{yang2025taco} & Likelihood & Likelihood-Ratio \\
\midrule
Handover Block  & $33.00\,\stddev{6.83}$ & $32.00\,\stddev{4.32}$ & $22.50\,\stddev{4.12}$ & $33.00\,\stddev{3.46}$ & $31.00\,\stddev{4.16}$ & $31.00\,\stddev{1.15}$ \\
Hanging Mug  & $29.50\,\stddev{3.42}$ & $30.00\,\stddev{2.83}$ & $30.00\,\stddev{1.63}$ & $32.50\,\stddev{4.43}$ & $27.50\,\stddev{7.19}$ & $31.50\,\stddev{3.42}$ \\
Place Fan  & $72.00\,\stddev{4.62}$ & $79.00\,\stddev{4.16}$ & $78.00\,\stddev{2.31}$ & $77.00\,\stddev{2.58}$ & $77.50\,\stddev{5.26}$ & $72.00\,\stddev{9.52}$ \\
Turn Switch  & $48.00\,\stddev{6.73}$ & $45.00\,\stddev{3.46}$ & $47.50\,\stddev{5.26}$ & $47.00\,\stddev{6.22}$ & $47.00\,\stddev{2.58}$ & $48.50\,\stddev{1.91}$ \\
Place Bread Skillet & $61.73\,\stddev{2.57}$ & $59.70\,\stddev{5.10}$ & $64.80\,\stddev{3.49}$ & $64.80\,\stddev{6.09}$ & $67.35\,\stddev{6.87}$ & $60.71\,\stddev{1.95}$ \\
Put Cabinet  & $37.50\,\stddev{4.43}$ & $37.00\,\stddev{2.58}$ & $39.50\,\stddev{3.00}$ & $41.00\,\stddev{2.58}$ & $35.50\,\stddev{4.12}$ & $41.00\,\stddev{2.58}$ \\
Scan Object  & $31.00\,\stddev{6.83}$ & $25.00\,\stddev{3.46}$ & $35.00\,\stddev{4.16}$ & $31.00\,\stddev{2.58}$ & $27.00\,\stddev{4.76}$ & $34.00\,\stddev{3.27}$ \\
Stack Blocks Three  & $41.00\,\stddev{4.16}$ & $45.00\,\stddev{3.46}$ & $44.00\,\stddev{3.65}$ & $37.50\,\stddev{1.91}$ & $41.50\,\stddev{7.72}$ & $39.50\,\stddev{4.43}$ \\
Click Bell  & $12.00\,\stddev{2.31}$ & $16.00\,\stddev{4.32}$ & $14.50\,\stddev{4.43}$ & $16.00\,\stddev{1.63}$ & $15.00\,\stddev{1.15}$ & $27.50\,\stddev{4.43}$ \\
Lift Pot  & $26.00\,\stddev{2.83}$ & $26.50\,\stddev{1.00}$ & $20.50\,\stddev{3.42}$ & $24.00\,\stddev{2.31}$ & $24.50\,\stddev{2.52}$ & $25.00\,\stddev{3.83}$ \\
\midrule
Overall & $39.17\,\stddev{1.46}$ & $39.52\,\stddev{1.00}$ & $39.63\,\stddev{0.90}$ & $40.38\,\stddev{1.38}$ & $39.38\,\stddev{1.91}$ & $\textcolor{bestmeanlightblue}{\mathbf{41.07}}\,\stddev{0.55}$ \\
\bottomrule
\end{tabular*}
\end{table}

\section{Detailed Inference Latency}
\label{app:latency-details}

\subsection{Total Latency Measurement}
\label{app:latency-total}
The measurement includes observation prefill, ten denoising steps, scoring, and selection. It additionally includes feature extraction and CFN inference for TACO, as well as tracking, masked-observation preparation, and both generation passes for PCD and SDN. CFN training and simulator stepping are excluded. For PCD and SDN, measurements cover subsequent requests with tracking already initialized.
All methods batch candidate generation through the flow action expert and reuse the observation-prefill cache within each condition.
We conduct measurements on a single RTX 4090 over ten requests, one for each LIBERO-Long task, following ten warmup calls. CUDA synchronization is applied to ensure accurate timing. Table~\ref{tab:latency-candidates-n2-n40} reports the mean and sample standard deviation across the ten requests, corresponding to Fig.~\ref{fig:latency-vs-N} in the main paper.

\begin{table}[htbp!]
\caption{\textbf{Total inference latency per action-chunk request, in milliseconds.} Each cell shows the mean above and $\pm$ sample standard deviation below, over ten requests, one per LIBERO-Long task, on one RTX 4090. $N$ denotes the positive-candidate count and $K$ the probe count. Measurements include perception, prefill, generation, scoring, and selection.}
\label{tab:latency-candidates-n2-n40}
\centering
\begingroup
\footnotesize
\setlength{\tabcolsep}{1.5pt}
\renewcommand{\arraystretch}{1}
\begin{tabular*}{\linewidth}{@{\extracolsep{\fill}}lc*{7}{c}@{}}
\toprule
& & \multicolumn{7}{c}{Number of candidates $N$} \\
\cmidrule(l){3-9}
Method & $K$ & 2 & 4 & 8 & 16 & 24 & 32 & 40 \\
\midrule
\multicolumn{9}{@{}l}{\textbf{$\pi_0$}} \\
PCD~\cite{wu2025pcd} & -- & \latencyvalue{422.09}{25.96} & \latencyvalue{449.80}{30.50} & \latencyvalue{530.70}{28.67} & \latencyvalue{721.25}{27.06} & \latencyvalue{926.70}{28.46} & \latencyvalue{1145.49}{27.02} & \latencyvalue{1346.04}{27.73} \\
SDN~\cite{nguyen2026sdn} & -- & \latencyvalue{441.99}{13.12} & \latencyvalue{473.24}{14.88} & \latencyvalue{553.71}{22.62} & \latencyvalue{756.15}{51.97} & \latencyvalue{936.30}{31.01} & \latencyvalue{1152.94}{22.48} & \latencyvalue{1346.86}{22.54} \\
TACO~\cite{yang2025taco} & -- & \latencyvalue{85.89}{1.75} & \latencyvalue{103.67}{2.07} & \latencyvalue{139.14}{0.27} & \latencyvalue{239.60}{0.20} & \latencyvalue{340.97}{0.44} & \latencyvalue{445.99}{0.28} & \latencyvalue{553.74}{0.32} \\
\addlinespace[2pt]
Likelihood & 1 & \latencyvalue{89.40}{0.34} & \latencyvalue{105.78}{0.29} & \latencyvalue{148.51}{0.27} & \latencyvalue{259.13}{0.22} & \latencyvalue{366.30}{0.26} & \latencyvalue{487.89}{0.24} & \latencyvalue{599.54}{0.27} \\
Likelihood & 4 & \latencyvalue{105.44}{0.21} & \latencyvalue{126.69}{0.50} & \latencyvalue{178.40}{0.27} & \latencyvalue{319.22}{0.31} & \latencyvalue{463.72}{0.31} & \latencyvalue{620.67}{0.26} & \latencyvalue{765.24}{0.16} \\
Likelihood-ratio & 1 & \latencyvalue{94.08}{0.29} & \latencyvalue{111.53}{0.27} & \latencyvalue{158.96}{0.31} & \latencyvalue{280.19}{0.38} & \latencyvalue{397.90}{0.22} & \latencyvalue{529.61}{0.21} & \latencyvalue{652.31}{0.19} \\
Likelihood-ratio & 4 & \latencyvalue{123.80}{0.33} & \latencyvalue{151.87}{0.32} & \latencyvalue{219.38}{0.20} & \latencyvalue{399.78}{0.32} & \latencyvalue{586.50}{0.18} & \latencyvalue{787.87}{0.25} & \latencyvalue{974.44}{0.22} \\
\midrule
\multicolumn{9}{@{}l}{\textbf{$\pi_{0.5}$}} \\
PCD~\cite{wu2025pcd} & -- & \latencyvalue{417.48}{19.68} & \latencyvalue{450.12}{23.85} & \latencyvalue{533.16}{20.08} & \latencyvalue{714.52}{21.89} & \latencyvalue{940.06}{21.28} & \latencyvalue{1156.59}{20.61} & \latencyvalue{1354.56}{21.80} \\
SDN~\cite{nguyen2026sdn} & -- & \latencyvalue{447.12}{11.01} & \latencyvalue{474.71}{16.68} & \latencyvalue{562.00}{26.74} & \latencyvalue{753.03}{37.30} & \latencyvalue{971.54}{28.46} & \latencyvalue{1176.55}{15.76} & \latencyvalue{1377.50}{16.63} \\
TACO~\cite{yang2025taco} & -- & \latencyvalue{92.54}{1.58} & \latencyvalue{109.75}{2.36} & \latencyvalue{150.91}{0.14} & \latencyvalue{239.62}{0.25} & \latencyvalue{352.91}{0.25} & \latencyvalue{464.22}{0.43} & \latencyvalue{561.01}{0.36} \\
\addlinespace[2pt]
Likelihood & 1 & \latencyvalue{96.66}{0.22} & \latencyvalue{116.70}{0.27} & \latencyvalue{161.29}{0.12} & \latencyvalue{258.11}{0.12} & \latencyvalue{388.01}{0.22} & \latencyvalue{508.91}{0.18} & \latencyvalue{617.79}{0.19} \\
Likelihood & 4 & \latencyvalue{110.50}{0.11} & \latencyvalue{135.58}{0.13} & \latencyvalue{192.78}{0.14} & \latencyvalue{318.46}{0.05} & \latencyvalue{481.14}{0.17} & \latencyvalue{634.27}{0.11} & \latencyvalue{773.04}{0.16} \\
Likelihood-ratio & 1 & \latencyvalue{101.86}{0.10} & \latencyvalue{123.34}{0.18} & \latencyvalue{172.21}{0.11} & \latencyvalue{279.56}{0.16} & \latencyvalue{420.91}{0.17} & \latencyvalue{550.51}{0.17} & \latencyvalue{668.97}{0.20} \\
Likelihood-ratio & 4 & \latencyvalue{130.49}{0.12} & \latencyvalue{162.77}{0.97} & \latencyvalue{236.74}{0.16} & \latencyvalue{398.73}{0.12} & \latencyvalue{608.85}{0.12} & \latencyvalue{803.76}{0.19} & \latencyvalue{983.30}{0.08} \\
\midrule
\multicolumn{9}{@{}l}{N1 ($N=1$): $\pi_0$: \latencyvalue{71.42}{0.24}\,ms; $\pi_{0.5}$: \latencyvalue{76.71}{0.13}\,ms.} \\
\bottomrule
\end{tabular*}
\endgroup
\end{table}

\begin{figure}[!htbp]
\centering
\includegraphics[width=0.8\linewidth,keepaspectratio]{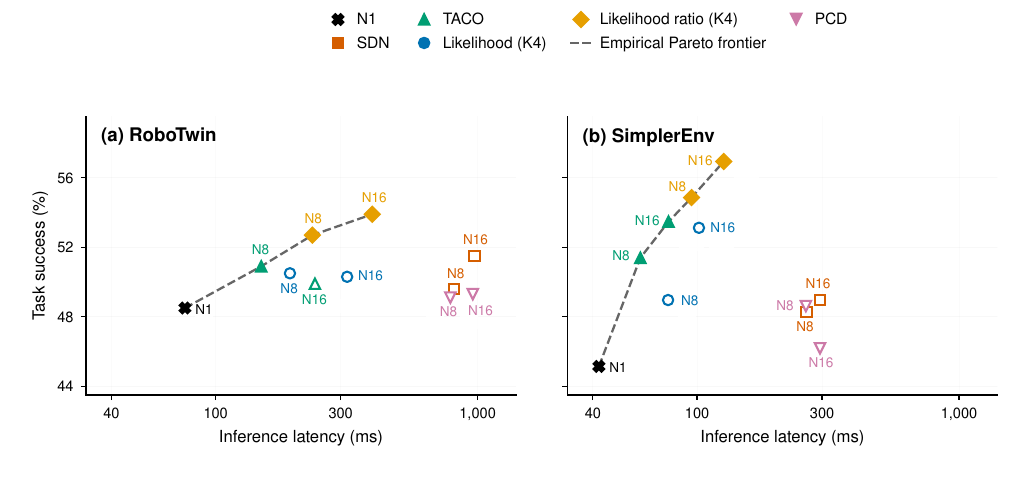}
\caption{\textbf{Success-latency tradeoffs on (a) RoboTwin and (b) SimplerEnv.} Each panel shows eleven configurations: N1 and N8/N16 for each selector, with K4 for our methods. Latency is measured on RTX 4090. RoboTwin uses $\pi_{0.5}$ and SimplerEnv uses $\pi_0$. Filled markers and dashed guides denote each panel's empirical Pareto frontier. Both panels share logarithmic latency and linear success axes.}
\label{fig:robotwin-simplerenv-success-latency}
\label{fig:robotwin-success-latency}
\label{fig:simplerenv-success-latency}
\end{figure}

\begin{figure}[!htbp]
\centering
\includegraphics[width=0.96\linewidth,keepaspectratio]{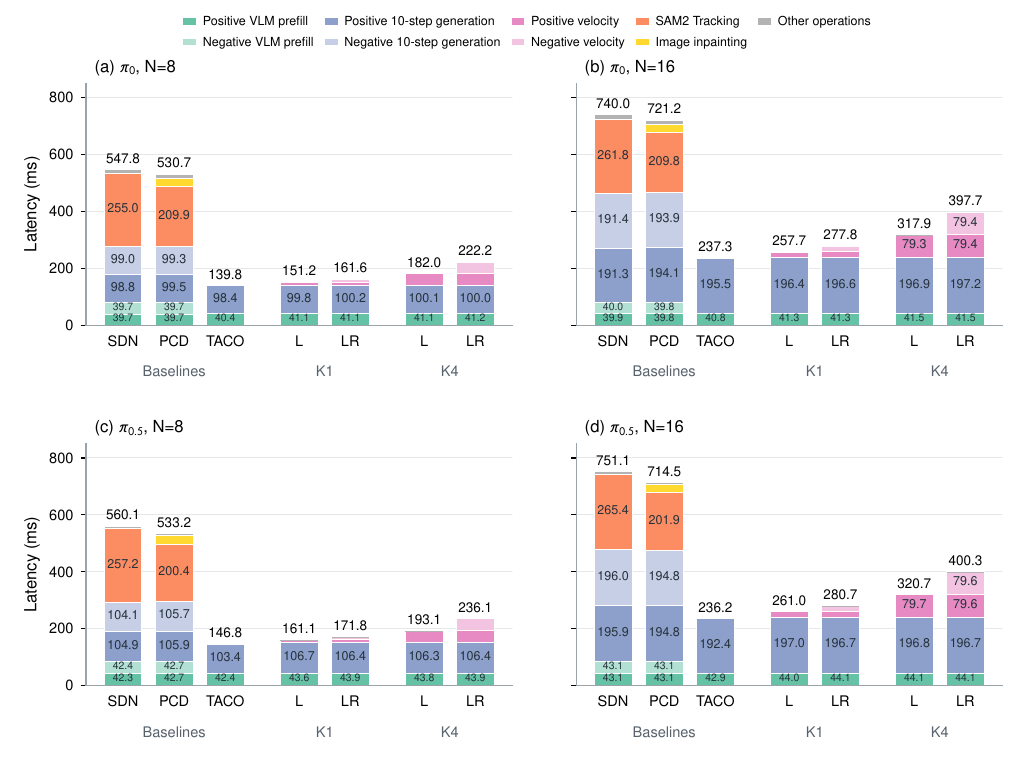}
\caption{\textbf{Latency composition of SDN, PCD, TACO, and likelihood-based selectors.} Columns use $N=8$ (left) and $N=16$ (right), with $\pi_0$ above and $\pi_{0.5}$ below, on one RTX 4090. L/LR denote likelihood/likelihood-ratio scoring. K1/K4 denote probe counts. Segments show mean stage times. Numbers above bars give totals, and numbers inside segments give selected stage means, all in milliseconds. These measurements are collected independently of the measurements reported above, resulting in minor differences in the measured totals.}
\label{fig:latency-stages-n8}
\end{figure}

\subsection{Success-Latency Tradeoff}
\label{app:robotwin-success-latency}
Figure~\ref{fig:robotwin-success-latency} shows the RoboTwin 2.0 and SimplerEnv success rates in Table~\ref{tab:overall-results} together with inference latency measured on RTX 4090. We show all eleven measured configurations: single-sample execution and N8/N16 for each selector, with four probes for our methods. N8 TACO and N8/N16 likelihood-ratio scoring extend the empirical success-latency frontier beyond single-sample execution. N16 likelihood-ratio scoring offers the highest observed mean success among these settings, while N8 provides a lower-latency operating point. Although TACO N8 lies on the Pareto frontier of RoboTwin, likelihood N8 achieves comparable performance without task-specific auxiliary network training, making it a practical alternative to TACO N8 in deployment.

The SimplerEnv frontier rises more steeply than the RoboTwin frontier because it combines larger success gains with a smaller relative latency increase. On SimplerEnv, N16 likelihood-ratio scoring raises success from $45.14\%$ to $56.94\%$ while increasing latency from $42.18$ to $126.43$\,ms, approximately $3.00\times$ the single-sample cost. A key computational reason is the much shorter action-chunk horizon: SimplerEnv uses $H=4$, compared with $H=50$ on RoboTwin. The shorter action sequence reduces computation by the flow action expert for both candidate generation and residual scoring, making additional candidates and probes less costly. With shared observation-prefill caching, this lower incremental flow cost supports a more favorable success-latency tradeoff.

\subsection{Stage-Level Latency}
\label{app:latency-stages}
Figure~\ref{fig:latency-stages-n8} breaks down GPU computation into observation prefill, candidate generation, full-condition scoring, blocked-condition scoring, and other operations. Prefill remains nearly constant at $41$-$44$ ms because candidates share the same observation cache. Generation takes $100$-$107$ ms at $N=8$ and about $197$ ms at $N=16$. With four probes, each scoring condition takes approximately $40$-$43$ ms and $79$-$80$ ms, respectively.
Likelihood scoring uses only the full-condition passes, whereas likelihood-ratio scoring adds the blocked-condition passes, approximately doubling the scoring cost. Each additional probe therefore adds one batch of $N$ velocity evaluations for likelihood scoring and two for likelihood-ratio scoring, without repeating prefill or generation.

\section{Detailed Experimental Results for DSRL}
\label{app:dsrl}

\vspace{3pt}
\noindent\textbf{Reinforcement learning in noise space.}
DSRL~\cite{wagenmaker2025dsrl} trains a noise-space policy $\pi_\psi(\cdot\mid c)$ for a target task while keeping the VLA generator $f_\theta$ frozen. As described in Section~\ref{sec:method-applications}, the actor proposes a noise vector $z$ and the generator transforms it into an action chunk $A$. After execution over $H_{\mathrm{exec}}$ steps, the transition $(c,z,r,c')$ is added to the replay buffer. In the DSRL-SAC variant used here, Soft Actor-Critic (SAC)~\cite{haarnoja2018sac} provides the off-policy, entropy-regularized actor-critic updates. A critic estimates the return associated with each noise choice, and the actor learns to favor high-return choices while retaining entropy-based exploration. This changes the sampling strategy within the frozen generator's action coverage, allowing task rewards to guide selection beyond policy likelihood alone.

\begin{table}[!t]
\caption{\textbf{DSRL training and warmup configuration for original and likelihood-guided ($N=8$, $K=1$) warmup.} Both strategies use the same frozen $\pi_0$ generator and subsequent SAC training procedure. Warmup budgets are thresholds in action-query transitions. SAC updates begin after a collected trajectory brings the replay buffer above the threshold.}
\label{tab:dsrl-training-config}
\centering
\small
\setlength{\tabcolsep}{6pt}
\renewcommand{\arraystretch}{1.12}
\begin{tabular}{@{}p{0.40\linewidth}p{\dimexpr0.60\linewidth-2\tabcolsep\relax}@{}}
\toprule
\textbf{Shared setting} & \textbf{Value} \\
\midrule
Frozen VLA checkpoint & OpenPI $\pi_0$ LIBERO checkpoint \\
Task & LIBERO-90 cream-cheese-to-tray \\
Prediction / execution horizon & $H=50$ / $H_{\mathrm{exec}}=20$ \\
Noise-space action & 32-dimensional vector repeated over 50 prediction steps \\
Warmup threshold & 500 query transitions \\
Update-to-data ratio & 20 gradient updates per new query transition\\
Minibatch size & 256 \\
Actor / critic / temperature learning rate & $10^{-4}$ / $3\times10^{-4}$ / $3\times10^{-4}$ \\
Actor and critic hidden widths & $(128,128,128)$ \\
Number of critics / reduction & 10 / mean \\
Discount factor / target-update coefficient & $\gamma=0.999$ / $\tau=0.005$ \\
Image input resolution & $64\times64$ \\
Image encoder & Four convolutional layers, 32 channels each, with group normalization and spatial softmax \\
\midrule
\textbf{Warmup setting} & \textbf{Original / likelihood-guided ($N=8$, $K=1$)} \\
\midrule
Candidate-generation noise & $\mathcal N(0,I_{32})$ for both strategies \\
Candidates per query & $N=1$ / $N=8$ \\
Residual probes & None / $K=1$, standard Gaussian, $t_\star=0.5$ \\
Scoring region & Not applicable / $20\times7$ execution region \\
\bottomrule
\end{tabular}
\end{table}

\vspace{3pt}
\noindent\textbf{Configuration.}
We use a warmup threshold of 500 action-query transitions, completing the current trajectory before collection stops. Across the same three training seeds as Fig.~\ref{fig:dsrl-warmup}, pooled warmup trajectory success rates are $8.75\%$ for original warmup, $14.63\%$ for likelihood-guided warmup with $N=8$ and $K=1$, $21.95\%$ for likelihood-guided warmup with $N=16$ and $K=4$, and $8.64\%$ for SDN-guided warmup with $N=8$. All four strategies are trained and evaluated through 200k gradient updates. Each curve summarizes three training seeds at 23 evaluation checkpoints, with each checkpoint evaluated on the same 50 initial states. During training data collection, including warmup, each trajectory begins with the environment's random reset, which samples a task configuration rather than selecting from the 50 evaluation states.
Table~\ref{tab:dsrl-training-config} summarizes the shared training settings and the original versus likelihood-guided ($N=8$, $K=1$) warmup comparison.

\vspace{3pt}
\noindent\textbf{Results.}
Figure~\ref{fig:dsrl-warmup} shows that both likelihood-guided warmup variants improve success rates faster during early training than original and SDN-guided warmup. Their higher warmup success rates may provide more informative initial replay buffers for early learning.
The following analyses compare likelihood-guided warmup with $N=8$ and $K=1$ against original warmup. Both strategies use a warmup threshold of 500 queries.
Likelihood-guided warmup takes $282.76\pm2.85$\,s for data collection, compared with $222.07\pm4.38$\,s for original warmup, representing a $27.3\%$ increase.
We consider the first checkpoint at which the mean success curve reaches the target. The mean success curve first reaches at least $80\%$ at 30k updates with likelihood-guided warmup and at 60k updates with original warmup. The corresponding training times, including warmup but excluding all evaluations, are $23.22\pm0.19$ and $39.40\pm0.22$ minutes, respectively, corresponding to a $41.1\%$ reduction.

\section{A More General Likelihood-Ratio Framework}
\label{app:generalized-ratio}

The likelihood identity in Eq.~\eqref{eq:positive-likelihood} lets us combine multiple conditioning interventions in a single candidate score. Let $c$ be the original observation condition and let $\{c_i^+\}_{i=1}^{m}$ and $\{c_j^-\}_{j=1}^{n}$ be positive and negative conditions with nonnegative weights $\{\alpha_i\}_{i=1}^{m}$ and $\{\beta_j\}_{j=1}^{n}$, respectively. For example, a positive condition can emphasize a task-relevant image region or instruction phrase, while a negative condition can block access to selected parts of the conditioning context. Write $p(A\mid \tilde c)$ for the action density induced by the velocity field under condition $\tilde c$. We define
\begin{equation}
    G(A;c)=\log
    \frac{p(A\mid c)\prod_{i=1}^{m}p(A\mid c_i^+)^{\alpha_i}}
         {\prod_{j=1}^{n}p(A\mid c_j^-)^{\beta_j}}.
    \label{eq:generalized-ratio}
\end{equation}
The base condition has unit weight. Each additional positive term rewards support under its condition, and each negative term penalizes support under its condition.

Under the assumptions of Theorem~\ref{thm:positive-likelihood} for every condition, with the same action dimension $d$, applying Eq.~\eqref{eq:positive-likelihood} term by term gives
\begin{equation}
\begin{aligned}
    G(A;c)
    =R(A;c)+\sum_{i=1}^{m}\alpha_i R(A;c_i^+)
    -\sum_{j=1}^{n}\beta_j R(A;c_j^-)-\Delta C_d,
\end{aligned}
\label{eq:generalized-residual-score}
\end{equation}
where $\Delta=1+\sum_{i=1}^{m}\alpha_i-\sum_{j=1}^{n}\beta_j$ and $C_d=-d+\tfrac{d}{2}\log(2\pi e)$. For fixed weights, it is independent of $A$ and can be omitted when ranking candidates.
In practice, we replace each $R$ in Eq.~\eqref{eq:generalized-residual-score} with the estimator in Eq.~\eqref{eq:positive-estimator}, sharing the same $K$ time--noise probes across conditions and candidates. For ranking, the finite-sample noise-energy correction can also be omitted because it contributes the same value to every candidate. The original likelihood-ratio score in Eq.~\eqref{eq:contrast-score} is recovered with no additional positive conditions and a single negative condition $c^-$ of weight one. The choice of blocking intervention is not necessarily optimal across policies and tasks. Future work could explore selective interventions on visual regions, attention layers, and conditioning modalities.

\end{document}